%% file: main.tex
\pdfoutput=1

\documentclass[11pt]{article}

\usepackage[preprint]{acl}

\usepackage{times}
\usepackage{latexsym}

\usepackage[T1]{fontenc}

\usepackage[utf8]{inputenc}

\usepackage{microtype}

\usepackage{inconsolata}

\usepackage{graphicx}

\usepackage{amsmath}
\usepackage{amssymb}
\usepackage{amsthm}
\usepackage{booktabs}
\usepackage{array}
\usepackage{xcolor}
\usepackage{colortbl}
\usepackage{algorithm}
\definecolor{oursrow}{HTML}{EAF2FD}
\definecolor{groupink}{HTML}{6B6A64}
\newcommand{\grouprow}[2]{\multicolumn{#1}{@{}l}{\textcolor{groupink}{\textit{#2}}}\\}
\newcommand{\chg}[1]{\,{\scriptsize\textcolor{black!60}{(#1)}}}
\newcommand{\ind}{\hspace{0.7em}}
\newcolumntype{Y}{>{\raggedleft\arraybackslash}p{0.74cm}}
\newcommand{\spill}[1]{\makebox[0pt]{#1}}
\usepackage[noend]{algpseudocode}
\usepackage{pifont}
\usepackage{fvextra}
\usepackage{iftex}
\ifPDFTeX
  \newcommand{\promptcodes}{}
\else
  \begingroup\catcode`\—=\active\gdef—{\textemdash}\endgroup
  \newcommand{\promptcodes}{\catcode`\—=\active}
\fi
\usepackage[most]{tcolorbox}
\definecolor{promptframe}{HTML}{9AAAC2}
\definecolor{prompthead}{HTML}{E8EEF7}
\definecolor{promptback}{HTML}{FAFBFD}
\definecolor{promptink}{HTML}{2B3445}
\definecolor{promptvar}{HTML}{B4532A}
\newcommand{\thepromptname}{}
\newcommand{\promptname}[1]{\par\gdef\thepromptname{#1}}
\newcommand{\pvar}[1]{\textcolor{promptvar}{#1}}
\newenvironment{prompt}{\VerbatimEnvironment
  \begin{tcolorbox}[enhanced, breakable, arc=1.6pt, boxrule=0.45pt, colframe=promptframe, colback=promptback,
    colbacktitle=prompthead, coltitle=promptink, fonttitle=\footnotesize\bfseries, title=\thepromptname,
    titlerule=0.3pt, left=1.4mm, right=1.4mm, top=0.9mm, bottom=0.9mm, toptitle=0.6mm, bottomtitle=0.6mm,
    before skip=3pt, after skip=7pt, after upper={\vspace{-\baselineskip}}]
  \begin{Verbatim}[fontsize=\scriptsize, breaklines=true, commandchars=\\\{\}, formatcom=\color{promptink},
    codes={\promptcodes}]}
 {\end{Verbatim}\end{tcolorbox}}
\newcommand{\contribone}{\ding{182}}
\newcommand{\contribtwo}{\ding{183}}
\newcommand{\contribthree}{\ding{184}}

\providecommand{\noopsort}[1]{}

\theoremstyle{plain}
\newtheorem{proposition}{Proposition}
\newtheorem{corollary}{Corollary}
\newtheorem{appproposition}{Proposition}[section]
\newtheorem{applemma}[appproposition]{Lemma}
\theoremstyle{definition}
\newtheorem{assumption}{Assumption}[section]
\newtheorem{appremark}[appproposition]{Remark}

\title{More Agents, More Echo:\\ Why LLM Multi-Agent Systems Overlook What Only One Agent Knows}

\author{
  Enhao Huang\textsuperscript{1}\thanks{Equal contribution.} \quad
  Nanjun Zhou\textsuperscript{1}\footnotemark[1] \quad
  Yiming Li\textsuperscript{2}\thanks{Corresponding author: \href{mailto:liyiming.tech@gmail.com}{\texttt{liyiming.tech@gmail.com}}.} \quad
  Mengze Hong\textsuperscript{3} \\
  \textbf{Benying Tan\textsuperscript{4} \quad
  Zhan Qin\textsuperscript{1} \quad
  Kui Ren\textsuperscript{1}} \\[3pt]
  \textsuperscript{1}The State Key Laboratory of Blockchain and Data Security, Zhejiang University \\
  \textsuperscript{2}Nanyang Technological University \quad
  \textsuperscript{3}The Hong Kong Polytechnic University \\
  \textsuperscript{4}School of Artificial Intelligence, Guilin University of Electronic Technology
}

\begin{document}
\maketitle

\begin{abstract}
When the facts that favor the right answer are spread across agents while the facts they all share point elsewhere, LLM multi-agent systems follow the shared facts, and adding agents makes them worse. Social psychology knows this failure of human groups as the hidden-profile trap. Viewing the decision as truth discovery over the agents' messages, we trace the failure to echo, a dependence among sources that the system creates itself: agents spend their messages on what recipients already hold, and each added agent repeats every shared fact once more, so shared facts gain weight as the system grows; scripted confederates confirm that repeating shared facts lowers accuracy while repeating a hidden fact raises it. Existing remedies decide what to say from the sender's side, without seeing who holds what. We introduce a back-channel that makes holdings visible, so that each fact reaches the decision once: agents broadcast 8-byte fingerprints of their facts and relay only what some recipient lacks. It needs no training and plugs into any protocol, textual or latent. Across four models, it raises accuracy from 30.0\% to 93.8\% with Gemma, above all ten baselines, and from 20.7\% to 96.6\% with Qwen3.6-Plus, using fewer tokens; with 17 Gemma agents, it stays above 91\% while the default falls to 10.2\%. The trap and the remedy carry over to orchestrator--worker systems, latent communication and real web documents. Code and data are available at \url{https://github.com/EonHao/AgentEcho}.
\end{abstract}

\begin{figure}[t]
  \centering
  \includegraphics[width=\columnwidth]{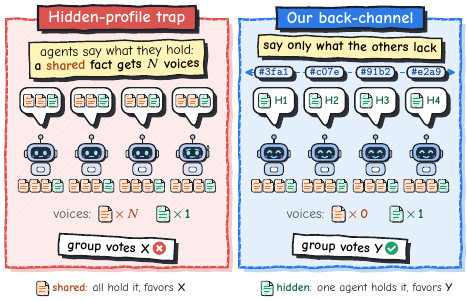}
  \caption{The hidden-profile trap and the back-channel. Every agent holds the shared facts (orange), which favor option X, and one hidden fact (green), which favors the correct option Y. \textbf{Left:} agents say what they hold, so each shared fact has $N$ voices and each hidden fact one; the echo grows with the number of agents, and the group votes X. \textbf{Right:} with the back-channel, agents broadcast 8-byte fingerprints of their holdings and say only what the others lack; no shared fact is repeated, and the group votes Y.}
  \label{fig:insight}
\end{figure}

\section{Introduction}
\label{sec:intro}

\begin{quote}
  \small\itshape
  ``In abbreviated form, by a kind of symbol, only the most essential information is passed on and passed on only to those concerned.''\par
  \smallskip
  {\raggedleft\upshape Friedrich A. Hayek, \textit{The Use of Knowledge in Society} (1945)\par}
\end{quote}

LLM agents now write and repair software, search and synthesize the web, and run multi-step workflows with tools \citep{yang2024sweagent,wei2025browsecomp}. As their tasks grow, the knowledge a task requires no longer sits with one agent: the documents exceed one context, and the tools, permissions and data belong to different parties. Deployed systems therefore divide the work among agents, from coordinators that dispatch up to a hundred sub-agents in Manus and Kimi to peer agents that message one another in Claude Code \citep{manus2025wide,kimi2026k25,anthropic2026agentteams}. In either form, the value of a multi-agent system rests on one capability: bringing the knowledge dispersed across agents to the point where the decision is made. A multi-agent decision is thus a truth-discovery problem: the system infers the answer from the claims of many sources \citep{yin2008truth,li2016survey}, and truth discovery has long shown that such claims must be weighed by their origin rather than counted, since sources that copy one another lend a value support it has not earned \citep{dong2009integrating}.

However, this capability is exactly where multi-agent systems fail. When the information that favors the right answer is spread across agents while the information they all share points elsewhere, the system follows the shared information: on HiddenBench, a multi-agent system reaches 30.1\% where a single agent given all the information reaches 80.7\%, and adding agents makes it worse \citep{li2026hiddenbench}. Reading the discussions, we find that agents spend their messages on what their recipients already know, which we call \emph{echo} (Figure~\ref{fig:insight}): with Gemma, 87\% of what agents convey is already known to its recipient with four agents, and 98\% with seventeen (Figure~\ref{fig:scaling}a). Echo turns the agents into dependent sources: each shared fact reaches the decision once per agent from a single origin, each hidden fact once, and the discussion counts claims in exactly the way truth discovery warns against. Human groups fail in the same way. Social psychology has studied this failure for four decades as the \emph{hidden profile} \citep{stasser1985pooling} and traces it to two regularities: (1) an item held by more members is more likely to be mentioned, the information sampling model \citep{stasser1987effects}, and (2) an item known to more members weighs more in the group's judgment, the common-knowledge effect \citep{gigone1993common}. Multi-agent systems reproduce both, and the number of agents amplifies them.

Existing remedies fall into three categories. (1) \emph{Efficiency methods} make messages cheaper through shorter summaries, budgeted sharing \citep{dong2026bandmas}, pruned communication graphs \citep{zhang2025agentprune}, or latent relays that pass fewer layers or cache positions \citep{shi2026kvcomm,zou2026latentmas,li2026obf}. Since each sender judges what to keep from its own side, they cut the echo and the unique knowledge alike. (2) \emph{Prompting and protocol methods} change what agents are told: to share everything, to expect asymmetric information, to reason about what others know, to disclose everything before discussing, or to share only when asked \citep{li2026hiddenbench,li2023tom,peng2026communication}. However, full disclosure repeats what everyone holds and grows with the number of agents, and a warning says that knowledge is distributed but not where. (3) \emph{Orchestration methods} add a secretary or coordinator that summarizes the discussion, keeps a ledger of known facts or requests missing evidence \citep{li2026hiddenbench,fourney2024magentic,babu2026consilience}; the coordinator, in turn, has to infer which agent holds what. All three share one limitation: an agent decides what to say without knowing what the others already hold.

The sampling model shows why this limitation is fundamental. Every agent holds every shared fact, so a shared fact is repeated more often as agents are added, whereas a fact held by one agent is said at most by that agent (\S\ref{sec:why}). Because repetition adds weight, as the common-knowledge effect describes, the pull toward the answer that the shared facts support grows with the system, whatever each agent does. In other words, echo is a property of how knowledge is distributed across the system, and no single agent can see that distribution. Our content coding confirms that individual bias is not the cause: an agent mentions 61\% of its hidden facts and 49\% of its shared ones, and the system still echoes (\S\ref{sec:human}). Human groups escape the hidden profile once members learn who knows what \citep{stasser1995expert,wegner1987transactive}, and truth discovery corrects for copying by estimating, after the fact, which sources depend on which \citep{dong2009integrating}. In a multi-agent system the dependence need not be estimated, since every agent knows what it holds. An intriguing question arises: \emph{can a multi-agent system escape the trap by making the distribution of knowledge visible, so that each agent says only what the others do not know and each fact reaches the decision once?}

The answer is positive. We propose a \emph{back-channel} that makes holdings visible. Specifically, before the discussion, every agent broadcasts an 8-byte fingerprint of each unit of information it holds, so that each agent learns which of its facts the others lack; agents then relay only what some recipient lacks. When holdings are reworded, a short list of them plays the same role. The back-channel is a machine version of ``who knows what'' and prevents the dependence that truth discovery has to estimate afterwards: it needs no training, costs a few bytes per unit, and plugs into any communication protocol, in text or in latent space.

We conduct extensive experiments on HiddenBench with four models (Ministral 3 3B, Gemma 4 E4B, GPT-6 Luna and Qwen3.6-Plus) and ten baselines. The back-channel is the most accurate method on every model: it raises accuracy over Default by 40 to 76 points (e.g., from 30.0\% to 93.8\% with Gemma and from 20.7\% to 96.6\% with Qwen3.6-Plus) while using fewer tokens. Adding agents that hold only the shared facts deepens the trap, as our analysis predicts: from 4 to 17 agents, Default falls from 30.0\% to 10.2\% with Gemma, whereas the back-channel stays above 91\%. Scripted confederates verify the cause: repeating the shared facts lowers accuracy, and repeating a hidden fact raises it ($-$11.8 and $+$27.4 points with seven confederates). The trap and the remedy carry over to orchestrator--worker systems, latent communication and real web documents.

Our main contributions are three-fold. \contribone~We identify echo as the mechanism of the hidden-profile failure in multi-agent systems, show with a simple sampling analysis why it grows with the number of agents, and verify it causally with confederates that separate repeated held facts, repeated new facts and equal-volume filler, in text and in latent communication. \contribtwo~We bridge multi-agent communication with truth discovery and the study of group decisions: echo is the copying among sources that defeats claim counting, and we fit the information sampling model to multi-agent discussions with human-style content coding, map each step of the failure onto a classic regularity of human groups, and show that four agents counteract the advantage of shared facts better than human groups do, while the advantage grows as agents are added. \contribthree~We propose a back-channel that makes holdings visible, the machine form of ``who knows what'', which cuts echo, keeps the knowledge unique to each agent in play and keeps the communication cost nearly flat in the number of agents.

\section{Related Work}
\label{sec:related}

\paragraph{Communication in LLM multi-agent systems.} Multi-agent frameworks organize LLM agents into conversations \citep{wu2024autogen}, role-playing societies \citep{li2023camel}, software teams \citep{hong2024metagpt,qian2024chatdev}, debates \citep{du2024debate,liang2024divergent} and ledger-keeping orchestrators \citep{fourney2024magentic}. Since messages multiply with the number of agents, a line of work makes communication cheaper by training agents to be concise \citep{chen2025optima}, pruning the communication graph \citep{zhang2025agentprune}, sending a message only when its estimated value exceeds its cost \citep{dong2026bandmas}, or replacing text with latent states such as key--value caches \citep{zou2026latentmas,fu2026c2c}, selected layers \citep{shi2026kvcomm} or selected positions \citep{li2026obf}. However, all of these methods decide what to send from the sender's side. We show that what matters under information asymmetry is what the recipients already hold, and our back-channel plugs into each of these protocols.

\paragraph{Failures of collective reasoning in LLM agents.} Failure taxonomies list inter-agent misalignment and information withholding among the main causes of multi-agent failures \citep{cemri2025mast}; LLM agents also conform to majorities \citep{zhang2024exploring,weng2025benchform}, and theory-of-mind prompting helps them model what partners know \citep{li2023tom}. Closest to our work, HiddenBench brings the hidden-profile paradigm to LLMs and attributes the failure to agents not inferring what others know \citep{li2026hiddenbench}. Related studies find that most of what two agents share proactively is already known to the partner \citep{peng2026communication}, that an orchestrator can track redundancy and request unshared evidence \citep{babu2026consilience}, and that failed three-agent groups choose the candidate with the most shared positive information \citep{toxtli2026hidden}. Building on these findings, we establish the mechanism (echo acting as emphasis, verified with a causal confederate design), explain its growth with the number of agents, and provide a remedy that acts on the distribution of knowledge rather than on each agent.

\paragraph{Truth discovery and source dependence.} Truth discovery infers true values from the conflicting claims of many sources by estimating source reliability jointly with the truth \citep{yin2008truth,li2014crh,li2016survey}, also in crowd sensing, where it has been made privacy-preserving \citep{miao2015privacy}. Voting and reliability weighting assume independent sources; when sources copy one another, copied values gain support, so later methods detect dependence from the claims and discount copiers \citep{dong2009integrating}. Recent work carries these ideas to LLMs: dependence-aware truth discovery counts agents that share a base model as about one vote \citep{bertiequille2026bptd}, and LLM aggregators are found to count part of every restatement as new evidence \citep{gao2026copies}. These methods aggregate claims that have already been made and infer the dependence from them. In a multi-agent system the dependence is created by communication and the holdings are known to their holders, so we prevent it before the decision instead of estimating it afterwards.

\paragraph{Information sharing in human groups.} In the hidden-profile paradigm, groups whose members hold different parts of the decisive information rarely find the best option \citep{stasser1985pooling,lu2012twentyfive}. Shared information is mentioned more because it has more holders \citep{stasser1987effects,stasser1989sampling}, is repeated more once mentioned \citep{larson1994discussion} and weighs more in the group's judgment \citep{gigone1993common}, although groups counteract part of this advantage \citep{reimer2010attenuate}; similarly, people treat repeated, correlated signals as independent \citep{demarzo2003persuasion,enke2019correlation}. The remedies that work make the distribution of knowledge visible: telling members who holds which expertise \citep{stasser1995expert}, transactive memory \citep{wegner1987transactive}, and asking advisors for what the decision maker does not know \citep{vanswol2007tell}, as speakers in dialogue tailor what they say to what their partners already know \citep{clark1991grounding,grice1975logic}. We measure these regularities in multi-agent systems with the same coding and models, and turn the human remedy into a protocol.

\paragraph{Homogenization and knowledge collapse.} Generative models narrow the diversity of what they and their users produce \citep{padmakumar2024writing,anderson2024homogenization,doshi2024generative,wu2025monoculture}, training on generated data erodes the tails of a distribution \citep{shumailov2024collapse}, and reliance on AI can collapse public knowledge toward its center \citep{peterson2025knowledge}. These works study collapse across users, models or training generations. In contrast, we identify a collapse inside a single multi-agent system: the knowledge unique to each agent is drowned out by repetition of what all agents share, and the decision collapses onto common knowledge.

\section{Method}

\begin{figure*}[t]
  \centering
  \includegraphics[width=\textwidth]{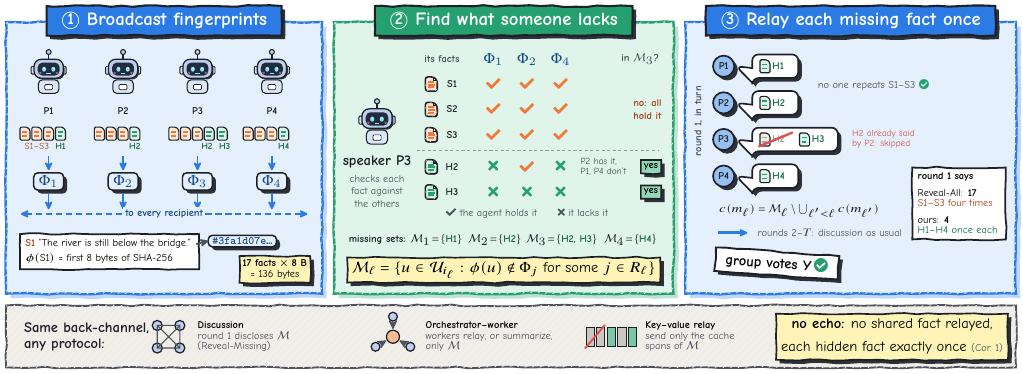}
  \caption{The back-channel on a worked example: four agents share S1--S3; P1 holds H1, P2 and P3 hold H2, P3 holds H3 and P4 holds H4. \textbf{(1)} Every agent broadcasts the fingerprints $\Phi_j$ of its holdings (8 bytes per fact). \textbf{(2)} The speaker's missing set $\mathcal{M}_\ell$ holds its facts that some recipient lacks: H2 enters $\mathcal{M}_3$ because P1 and P4 lack it, although P2 holds it. \textbf{(3)} Filtering relays each missing fact once, in speaking order; P3 skips H2, already relayed by P2. The first round conveys 4 facts instead of the 17 of Reveal-All, and the discussion then proceeds as usual. The same back-channel applies to orchestrator--worker systems and to key--value relay (bottom).}
  \label{fig:method}
\end{figure*}
\label{sec:method}

\subsection{Problem Formulation}
\label{sec:formulation}

\paragraph{Task and holdings.} A task consists of a question $q$, a set $\mathcal{O}$ of options containing the correct option $o^\star$, and a set $\mathcal{U} = \mathcal{S} \cup \mathcal{H}$ of information units. A multi-agent system consists of $N$ agents, indexed by $\mathcal{A} = \{1, \dots, N\}$. Every agent holds the shared units $\mathcal{S}$, and each hidden unit $h \in \mathcal{H}$ is held by exactly $k$ agents. Agent $i$ holds $\mathcal{U}_i = \mathcal{S} \cup \mathcal{H}_i$, where $\mathcal{H}_i \subseteq \mathcal{H}$ is the set of hidden units held by $i$. The task is called a \emph{hidden profile} if the shared units alone support a \emph{common-knowledge option} $o_{\mathrm{ck}} \neq o^\star$, while $\mathcal{S} \cup \mathcal{H}$ identifies $o^\star$.

\paragraph{Protocol.} A protocol fixes a sequence of turns $\ell = 1, \dots, L$ and, for each turn, a speaker $i_\ell \in \mathcal{A}$ and a set $R_\ell \subseteq \mathcal{A} \setminus \{i_\ell\}$ of recipients. One execution of the protocol on a task is called a \emph{run}. In a \emph{discussion}, the $N$ agents speak in turn for $T$ rounds ($L = NT$), and every message reaches all other agents, that is, $R_\ell = \mathcal{A} \setminus \{i_\ell\}$. In an \emph{orchestrator--worker} system, the $N-1$ workers each speak once to the remaining agent $d$, the decider, so that $R_\ell = \{d\}$. At turn $\ell$, the speaker produces a message
\[
  m_\ell = g\big(q, \mathcal{O}, \mathcal{U}_{i_\ell}, h_\ell\big),
\]
where $g$ is the language model of the agent and $h_\ell = (m_{\ell'})_{\ell' < \ell,\; i_\ell \in R_{\ell'}}$ denotes the messages the speaker has received before turn $\ell$. A message is text under a length budget $B$, the speaker's units verbatim, or a relay of the speaker's key--value cache. Its \emph{content} $c(m_\ell) \subseteq \mathcal{U}_{i_\ell}$ is the set of units it conveys: known exactly for verbatim and cache relay, and measured by content coding for text (\S\ref{sec:human}).

\paragraph{Decision.} After the last turn, each deciding agent $j$ (every agent in a discussion, the decider $d$ in an orchestrator--worker system) chooses an option $v_j \in \mathcal{O}$ based on $q$, $\mathcal{O}$, $\mathcal{U}_j$ and the messages it has received. Accuracy is the fraction of decisions with $v_j = o^\star$, and the \emph{common-knowledge share} is the fraction with $v_j = o_{\mathrm{ck}}$. Each deciding agent thus solves a truth-discovery problem in which every conveyance of a unit is a claim \citep{li2016survey}.

\paragraph{Echo.} Let $\mathcal{V}_j^{<\ell} = \bigcup_{\ell' < \ell,\; j \in R_{\ell'}} c(m_{\ell'})$ be the set of units that agent $j$ has received before turn $\ell$. A unit $u \in c(m_\ell)$ is an \emph{echo} for a recipient $j \in R_\ell$ if $u \in \mathcal{U}_j \cup \mathcal{V}_j^{<\ell}$, that is, if $j$ already holds it or has already received it; an echo is thus a claim that depends on evidence $j$ already has. The \emph{echo share} of a run is the fraction of pairs $(u, j)$ with $u \in c(m_\ell)$ and $j \in R_\ell$, taken over all turns $\ell$, for which $u$ is an echo for $j$.

\subsection{Why Echo Grows with the Number of Agents}
\label{sec:why}

Let $n_u = |\{\ell : u \in c(m_\ell)\}|$ be the number of times unit $u$ is conveyed. Following the information sampling model \citep{stasser1987effects}, we assume that each holder of a unit conveys it in at most one turn of a run, independently of the other holders, with probability $p_s$ if the unit is shared and $p_h$ if it is hidden (this independence concerns the holders' choices; the dependence of truth discovery concerns their claims, which repeat the same unit); Appendix~\ref{app:proofs} shows which results need these two conditions. In a discussion every agent speaks, so a shared unit has $N$ speaking holders and $\mathbb{E}[n_u] = Np_s$ for $u \in \mathcal{S}$, while $\mathbb{E}[n_u] = kp_h$ for $u \in \mathcal{H}$; every conveyance of a shared unit is an echo for each of its recipients. (In an orchestrator--worker system the decider does not speak, and $N$ is replaced by $N-1$.)

\begin{proposition}[emphasis grows with the number of agents]
\label{prop:emphasis}
Under the sampling model, the ratio of the expected numbers of conveyances of a shared unit and of a hidden unit is
\[
  \rho(N) = \frac{N p_s}{k p_h},
\]
which grows linearly in $N$ for all $p_s, p_h \in (0, 1]$, even if $p_s < p_h$, that is, even if agents individually prefer hidden units. Suppose further that a deciding agent scores each option $o$ by $\sum_{u} n_u\, w(u, o)$, where $w(u, o) = w_s > 0$ if $u \in \mathcal{S}$ and $o = o_{\mathrm{ck}}$, $w(u, o) = w_h > 0$ if $u \in \mathcal{H}$ and $o = o^\star$, and $w(u, o) = 0$ otherwise. If $\mathcal{S}$, $\mathcal{H}$, $k$, $p_s$ and $p_h$ do not depend on $N$, then the expected score of $o_{\mathrm{ck}}$ exceeds that of $o^\star$ for every
\[
  N > N_0 = \frac{k\, p_h\, w_h\, |\mathcal{H}|}{p_s\, w_s\, |\mathcal{S}|}.
\]
\end{proposition}

The proof is given in Appendix~\ref{app:proofs}, which also shows that in a discussion the expected echo share tends to one as $N$ grows (Proposition~\ref{prop:echo-share}) and that, for $N \ge 2N_0/p_h$, the count-weighted decision is $o_{\mathrm{ck}}$ with probability at least $1 - 4(1-p_s)/(Np_s)$ (Proposition~\ref{prop:collapse}). The scoring rule formalizes the common-knowledge effect \citep{gigone1993common} and is the claim counting of truth discovery, so Proposition~\ref{prop:emphasis} is the failure of voting under copying \citep{dong2009integrating}, with every added agent acting as one more copier of the shared units. Proposition~\ref{prop:emphasis} locates the cause in the number of holders of each unit, which no single agent observes: a remedy that changes how each agent writes, without telling it who holds what, changes $p_s$ and $p_h$ but not the factor $N$.

\subsection{The Back-Channel}
\label{sec:backchannel}

Truth discovery removes the dependence among sources by estimating it from their claims \citep{dong2009integrating}. In a multi-agent system the holdings that create it are known to their holders, so the back-channel removes it before any claim is made: it tells every speaker what its recipients hold before it speaks. Figure~\ref{fig:method} illustrates the back-channel, and Appendix~\ref{app:algorithm} gives its pseudocode.

\paragraph{Fingerprints and broadcast.} Let $\phi(u)$ denote the first 8 bytes of the SHA-256 hash of $u$. Before the first turn, every recipient $j \in \bigcup_\ell R_\ell$ broadcasts $\Phi_j = \{\phi(u) : u \in \mathcal{U}_j\}$. The speaker at turn $\ell$ then knows, for each of its units, which recipients lack it, and forms its \emph{missing set}
\[
  \mathcal{M}_\ell = \{u \in \mathcal{U}_{i_\ell} : \phi(u) \notin \Phi_j \text{ for some } j \in R_\ell\}.
\]

\paragraph{Filtering.} The speaker relays exactly the missing units that no earlier turn has relayed,
\[
  c(m_\ell) = \mathcal{M}_\ell \setminus \bigcup_{\ell' < \ell} c(m_{\ell'}),
\]
and the protocol runs unchanged on these units: a verbatim or cache relay carries them, and a text message under budget $B$ is written from them alone. In a discussion, filtering turns first-round disclosure of all holdings \citep[Reveal-All;][]{li2026hiddenbench} into disclosure of the missing set (Reveal-Missing).

\paragraph{Lists.} Fingerprints match only verbatim copies. When holdings are reworded, recipient $j$ sends a short list $\Lambda_j$ of its holdings (one line per unit, or document titles), and the speaker reads it before writing: $m_\ell = g\big(q, \mathcal{O}, \mathcal{U}_{i_\ell}, \{\Lambda_j\}_{j \in R_\ell}, h_\ell\big)$.

\begin{corollary}
\label{cor:filter}
Assume that $N > k$ and that every message is a filtered relay, as in the disclosure round of Reveal-Missing. Then (i) no shared unit is ever conveyed, and every hidden unit is conveyed at most once; (ii) in a discussion, the echo share is at most $(k-1)/(N-1)$, the fraction of recipients that also hold a relayed hidden unit, and in an orchestrator--worker system it is zero; (iii) if, moreover, fingerprints do not collide, every hidden unit that some recipient lacks is conveyed exactly once, so that $\rho(N) = 0$ for all $N$; (iv) under the conditions of (iii), let a deciding agent $j$ score each option by $\tilde\Sigma_j(o) = \sum_{u \in \mathcal{U}} c_j(u)\, w(u, o)$, where $c_j(u)$ counts $u$ once if $j$ holds it and once per delivery to $j$. Then $c_j(u) = 1$ for every unit, except that in a discussion $c_j(u) = 2$ for a hidden unit that $j$ holds and another holder relays; hence $\tilde\Sigma_j(o^\star) - \tilde\Sigma_j(o_{\mathrm{ck}}) \ge w_h |\mathcal{H}| - w_s |\mathcal{S}|$, the lead under full information, for every $N$.
\end{corollary}

Part (iv) connects the back-channel to truth discovery: a decider that simply counts what it holds and hears already weighs every unit once, by its origin, so it needs no estimate of which sources depend on which, and the lead of the correct option no longer shrinks as agents are added.

\paragraph{Cost.} In a discussion the broadcast costs $8 \sum_j |\mathcal{U}_j|$ bytes; in an orchestrator--worker system the decider sends each worker, before it speaks, the fingerprints of the units it holds or has received. The back-channel needs no training or access to model internals, and it leaves the protocol unchanged. With 17 agents in the orchestrator--worker setting, the fingerprints and the remaining messages together amount to 1.3~kB per decision for verbatim text and 12.6~MB for full cache relay, against 8.9~kB and 200.8~MB without the back-channel (Appendix~\ref{app:ow}).

The back-channel is the protocol form of the remedy that works for human groups, making the distribution of knowledge visible \citep{stasser1995expert}. Informing agents that information is asymmetric changes how each agent writes but tells it nothing about its recipients (\S\ref{sec:ablation}); disclosing everything conveys every shared unit once per agent, so that $n_u = N$ (\S\ref{sec:main}).

\section{Experiments}
\label{sec:experiments}

We evaluate the account of \S\ref{sec:why} and the back-channel of \S\ref{sec:backchannel} along six questions: whether the back-channel improves multi-agent decisions against existing remedies (\S\ref{sec:main}); whether the findings hold in another architecture and on real documents (\S\ref{sec:generalization}); how echo, decisions and cost change with the number of agents (\S\ref{sec:scaling}); which part of the back-channel carries its value (\S\ref{sec:ablation}); why echo harms the decision (\S\ref{sec:mechanism}); and how multi-agent systems compare with human groups (\S\ref{sec:human}).

\subsection{Experimental Setup}
\label{sec:setup}

\paragraph{Tasks.} HiddenBench \citep{li2026hiddenbench} contains 65 hidden-profile tasks, 58 designed for four agents and 7 for three. Each task has a scenario, three or four options, 3--8 shared facts and one hidden fact per agent; the shared facts support a wrong option. For each task we define the common-knowledge option as the answer GPT-6 Luna gives from the shared facts alone (majority over four option orders, 94.6\% agreement); it is never the correct answer. For $N$ above a task's native size, the added agents hold the shared facts only (\S\ref{sec:scaling}).

\paragraph{Harness.} We follow the discussion harness of \citet{li2026hiddenbench}: agents speak in turn, each message is visible to all, messages are one or two sentences, and after $T$ rounds every agent votes with a rationale. We use $T = 5$. Each comparison is repeated over sessions that vary the speaking order and the option order: five sessions per task in the main comparison and three in the other experiments. Accuracy is the share of agents that vote for the correct option, averaged over sessions; we also report the majority rule. Figure~\ref{fig:framework} in Appendix~\ref{app:framework} shows the harnesses; prompts are in Appendix~\ref{app:prompts}.

\paragraph{Models and decoding.} Two open models, Ministral 3 3B Instruct and Gemma 4 E4B, and two frontier models through their APIs, GPT-6 Luna and Qwen3.6-Plus. All agents in a system run the same model, with the decoding its model card recommends: Ministral at temperature 0.1, Gemma with its default sampling and thinking off, and both API models at their default reasoning or thinking mode (Appendix~\ref{app:models}).

\paragraph{Baselines.} We compare with representatives of the three directions of \S\ref{sec:intro}. \emph{Efficiency}: AgentPrune \citep{zhang2025agentprune}, which prunes redundant messages from the communication graph, and BANDMAS \citep{dong2026bandmas}, under which an agent speaks only when the estimated value of its message exceeds its cost; both are calibrated on held-out tasks by five-fold cross-validation over tasks. \emph{Prompting and protocol}: the \emph{Share All} and \emph{Informing Asymmetry} prompts \citep{li2026hiddenbench}; \emph{theory-of-mind prompting}, in which agents first reason about what the others know \citep{li2023tom}; \emph{Reveal-All}, in which every agent discloses all its information in the first round \citep{li2026hiddenbench}; and \emph{share-on-request}, in which agents share information only when asked \citep{peng2026communication}. \emph{Orchestration}: a \emph{secretary} that summarizes the discussion each round \citep{li2026hiddenbench}, and \emph{Consilience} \citep{babu2026consilience}, an orchestrator that tracks the agents' beliefs and routes each turn by their divergence, the redundancy of the discussion and the evidence it adds. Latent relays \citep{shi2026kvcomm,zou2026latentmas} cannot run inside a text discussion and are compared in the orchestrator--worker setting (\S\ref{sec:generalization} and Appendix~\ref{app:ow}). We evaluate the back-channel by filtering the first-round disclosure (\emph{Reveal-Missing}).

\paragraph{Metrics.} Accuracy; \emph{common-knowledge vote share}, the share of votes for the common-knowledge option; \emph{hidden coverage}, the share of hidden facts mentioned at least once; \emph{echo share} (\S\ref{sec:formulation}), measured by content coding (Appendix~\ref{app:sampling}); and tokens per decision. Each metric is averaged over sessions within a task; paired differences between methods are tested with a Wilcoxon signed-rank test over tasks, and 95\% confidence intervals come from a bootstrap that resamples tasks.

\subsection{Main Results}
\label{sec:main}

\begin{table*}[t]
  \caption{HiddenBench discussion harness, $N = 4$ (58 tasks) and $N = 3$ (7 tasks), five sessions per task. Acc.: accuracy (\%); CK: common-knowledge vote share (\%); Tok.: tokens per decision (thousands). Per model, bold: best, underlined: second best. A method that does not raise accuracy above Default leaves the hidden profile unsolved.}
  \label{tab:main}
  \centering
  \footnotesize
  \input{tables/table1}
\end{table*}

\paragraph{Open models.} As shown in Table~\ref{tab:main}, the back-channel is the most accurate method on both open models, 15.3 points above the strongest baseline, Reveal-All, with Gemma and 8.0 points with Ministral. Baselines that do not tell agents who lacks what move accuracy by at most 23 points from Default, and Consilience stays 18 to 19 points below the back-channel at 9 to 12 times its tokens. Reveal-All comes closest, but it also discloses the shared facts; filtering the same disclosure is more accurate and 22--26\% cheaper (Appendix~\ref{app:cost}).

\paragraph{Frontier models.} Stronger models fall into the same trap: with Default, GPT-6 Luna and Qwen3.6-Plus reach only 34.7\% and 20.7\%. The back-channel raises them to 96.8\% and 96.6\% with fewer tokens than Default, and it is again the most accurate method on both. The closest baselines pay for their accuracy: Consilience reaches 94.1\% with Qwen3.6-Plus, but at nine times the tokens of the back-channel, and Reveal-All stays 4.7 points below it, since an unfiltered disclosure still repeats the shared facts and doubles the votes for the common-knowledge option; with GPT-6 Luna, Reveal-All is on par in accuracy but uses 25\% more tokens.

\subsection{Generalization}
\label{sec:generalization}

\paragraph{Orchestrator--worker systems.} The trap and the remedy carry over to an orchestrator--worker system, where one decider receives one message from each of up to 16 workers. The back-channel improves every protocol on both open models, text and latent alike (18 of 18 comparisons with McNemar $p < 0.05$), by up to 36.9 points for key--value relay, while receiver-blind relay of key--value caches falls below the decider alone as workers are added (Appendix~\ref{app:ow}).

\paragraph{Real documents.} On BC-HP, a hidden-profile version of BrowseComp-Plus \citep{chen2026browsecompplus} built from real web documents, the back-channel is again the most accurate method on both models, 9.9 points above Reveal-All with Gemma and with 37\% fewer tokens (Appendix~\ref{app:bcp}). Checks under deterministic decoding and of the content coder are in Appendix~\ref{app:robust}.

\subsection{Scaling Experiments}
\label{sec:scaling}

\begin{figure}[t]
  \centering
  \includegraphics[width=\columnwidth]{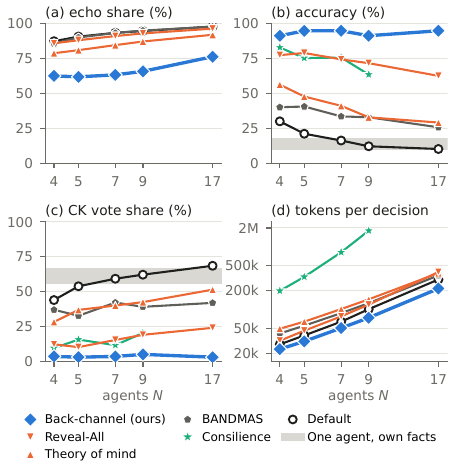}
  \caption{Scaling the number of agents $N$ with Gemma 4 E4B; the added agents hold only the shared facts. Consilience, whose cost grows with $N^3$, runs up to $N = 9$ on 20 tasks.}
  \label{fig:scaling}
\end{figure}

\paragraph{More agents deepen the trap.} As shown in Figure~\ref{fig:scaling}, adding agents that hold only the shared facts lowers the accuracy of Default by 19.8 points from $N = 4$ to $N = 17$, below a single agent deciding from its own facts, as Proposition~\ref{prop:emphasis} predicts. The decline is not a dilution by the added agents: the original members, who hold the hidden facts, fall from 30.0\% to 10.7\%, below the 14.2\% of their own votes before the discussion (Appendix~\ref{app:members}). Each added agent repeats the shared facts once more, so their weight grows with $N$ while that of each hidden fact stays fixed: 87\% of what Default agents convey is already known to the recipient at $N = 4$, and 98\% at $N = 17$. The remedies that do not tell agents who holds what decline as well, by 14 to 27 points.

\paragraph{The back-channel keeps the decision stable.} With the back-channel, accuracy stays between 91.3\% and 94.9\% at every $N$, as Corollary~\ref{cor:filter} predicts, since the added agents hold nothing the others lack. At $N = 17$, it is 32.3 points above Reveal-All and the cheapest method, with 217k tokens per decision against 398k for Reveal-All.

\subsection{Ablation Studies}
\label{sec:ablation}

\begin{table*}[t]
  \caption{Ablations of the back-channel on the tasks of Table~\ref{tab:main}. Acc.: accuracy (\%); CK: common-knowledge vote share (\%); Tok.: tokens per decision (thousands). The first two rows are from Table~\ref{tab:main} (five sessions per task), the others have three sessions per task; the rows over $T$ give accuracy at $T = 1 / 3 / 5 / 10$. Informing Asymmetry says that information is distributed, not where; random disclosure discloses as many units as the back-channel, drawn at random; unlimited length lifts the length limit of Default.}
  \label{tab:ablation}
  \centering
  \footnotesize
  \setlength{\tabcolsep}{2.35pt}
  \begin{tabular}{@{}l*{12}{Y}@{}}
    \toprule
     & \multicolumn{3}{c}{Ministral 3 3B} & \multicolumn{3}{c}{Gemma 4 E4B} & \multicolumn{3}{c}{GPT-6 Luna} & \multicolumn{3}{c}{\spill{Qwen3.6-Plus}} \\
    \cmidrule(lr){2-4}\cmidrule(lr){5-7}\cmidrule(lr){8-10}\cmidrule(lr){11-13}
    Variant & Acc.$\uparrow$ & CK$\downarrow$ & Tok.$\downarrow$ & Acc.$\uparrow$ & CK$\downarrow$ & Tok.$\downarrow$ & Acc.$\uparrow$ & CK$\downarrow$ & Tok.$\downarrow$ & Acc.$\uparrow$ & CK$\downarrow$ & Tok.$\downarrow$ \\
    \midrule
    \rowcolor{oursrow}\textbf{Back-channel} (ours) & 73.9 & 13.5 & 28.5 & 93.8 & 3.4 & 22.7 & 96.8 & 2.8 & 28.6 & 96.6 & 2.5 & 51.9 \\
    \addlinespace[3pt]
    \grouprow{13}{What the agents are told or disclose}
    \ind Informing Asymmetry & 38.1 & 37.0 & 44.5 & 36.1 & 40.4 & 27.5 & 76.5 & 19.6 & 33.7 & 35.1 & 43.8 & 72.6 \\
    \ind Random disclosure & 38.5 & 37.7 & 29.4 & 50.7 & 29.6 & 23.1 & 73.2 & 20.4 & 34.7 & 42.7 & 38.4 & 59.9 \\
    \ind Unlimited length & 26.7 & 42.7 & 439.8 & 32.2 & 44.2 & 123.0 & 31.8 & 51.9 & 57.9 & 18.7 & 57.4 & 249.0 \\
    \addlinespace[3pt]
    \grouprow{13}{Rounds $T = 1 / 3 / 5 / 10$, accuracy}
    \ind Back-channel & \multicolumn{3}{c}{{\scriptsize 84.4/70.3/75.8/73.1}} & \multicolumn{3}{c}{{\scriptsize 92.3/92.4/92.1/92.8}} & \multicolumn{3}{c}{{\scriptsize 97.3/96.5/97.4/95.0}} & \multicolumn{3}{c}{{\scriptsize 95.8/96.9/95.9/96.4}} \\
    \ind Default & \multicolumn{3}{c}{{\scriptsize 35.7/34.0/26.9/36.4}} & \multicolumn{3}{c}{{\scriptsize 19.7/27.5/35.7/33.7}} & \multicolumn{3}{c}{{\scriptsize 39.0/36.7/34.5/34.9}} & \multicolumn{3}{c}{{\scriptsize 21.1/20.2/20.1/18.5}} \\
    \bottomrule
  \end{tabular}
\end{table*}

\paragraph{Where, not that.} Telling agents that information is distributed does not solve the trap: Informing Asymmetry stays 20 to 62 points below the back-channel on every model (Table~\ref{tab:ablation}). A forewarned agent cannot tell which of its facts others lack, the distinction between forewarning and assigned expertise in human groups \citep{stasser1995expert}.

\paragraph{Selection, not volume.} Disclosing as many facts as the back-channel but drawn at random costs 24 to 54 points, because a random draw resends shared facts and drops missing ones. Talking more does not help either: without a length limit, Default is no more accurate at up to 11.6 times its tokens, and ten rounds keep it below 40\%, whereas the back-channel needs a single round. The same holds in the orchestrator--worker setting, where a random selection of the same size halves the accuracy of forwarding everything (Appendix~\ref{app:ow}).

\paragraph{Holdings or history.} A speaker can also avoid repetition without knowing who holds what, by skipping what the transcript already contains. This Reveal-Unique protocol conveys every unit once: it removes the factor $N$ of Proposition~\ref{prop:emphasis}, but unlike the back-channel it still conveys every shared unit once, and the two differ only in the first speaker's message (Appendix~\ref{app:unique}). With Gemma, Reveal-Unique lies between the two: it raises accuracy from 78.5\% (Reveal-All) to 85.9\%, and the back-channel raises it further to 93.8\% with fewer tokens (Table~\ref{tab:unique}). Removing repetition from the transcript thus recovers about half of the gain; the other half requires knowing what the recipients hold.

\paragraph{Fingerprints or lists.} When holdings are reworded, fingerprints match nothing. In the discussion, with every shared fact reworded so that no two agents hold the same text, the back-channel still raises Gemma from 28.5\% to 71.2\%, close to Reveal-All; in the two-agent relay, a short list of holdings recovers the full gain (Appendix~\ref{app:reworded}).

\subsection{Mechanism Analysis}
\label{sec:mechanism}

\paragraph{Repetition acts as emphasis.} To test the account causally, we add $e \in \{1, 3, 7\}$ scripted confederates to a four-agent discussion; in every round they repeat the shared facts (\emph{held}), a hidden fact of a real agent (\emph{new}) or length-matched facts of another task (\emph{filler}), and we measure the votes of the real agents (Appendix~\ref{app:confed}). With Gemma, held confederates lower accuracy as their number grows ($-11.8$ points with seven, $p = 0.003$), new ones raise it by more than 26 points, and filler changes neither, so the harm comes from repeating what the recipients hold, not from volume. Relaying key--value caches shows the same contrast with larger effects: caches that repeat held facts cost 43 to 54 points, more than twice equal-volume filler (Appendix~\ref{app:relay}).

\paragraph{The decision collapses even when the unique knowledge arrives.} In Default discussions in which every hidden fact is mentioned at least once, Gemma agents still choose correctly only 44--51\% of the time, about half the accuracy of the back-channel, because a hidden fact mentioned once competes with shared facts mentioned many times (Appendix~\ref{app:collapse}).

\subsection{Comparison with Human Groups}
\label{sec:human}

Following the content coding of human hidden-profile studies, we code every message for the facts it conveys and fit the information sampling model (Appendix~\ref{app:sampling}). Agents individually favor the facts only they hold (with Gemma, 61\% of hidden against 49\% of shared facts mentioned), yet discussion still favors the shared ones because every agent holds them. With four agents, this advantage is a third of what the sampling model predicts (ratio 0.32, against 0.55 for human groups), so agents counteract the bias better than people do; with 17 agents it rises to 0.72, as Proposition~\ref{prop:emphasis} predicts.

\section{Conclusion}
\label{sec:conclusion}

LLM multi-agent systems fall into the hidden-profile trap for the reason human groups do: a fact that every agent holds is repeated by every agent, so the facts all agents share outweigh the facts that only one agent holds, and the imbalance grows with the number of agents. In the terms of truth discovery, echo turns the agents into dependent sources whose claims the decision counts instead of weighing them by origin. No single agent can see how knowledge is distributed, which is why remedies that change how each agent writes leave the trap in place. A back-channel that makes holdings visible removes the trap at its source: at a few bytes per fact and without training, agents pass on only what their recipients lack, so that each fact reaches the decision once, which keeps the decision stable as agents are added and carries over to latent communication and to real documents. As multi-agent systems grow, what an agent should say depends on what the others already hold, and making holdings visible becomes a component of the communication protocol itself; in Hayek's words, the system then passes information on only to those concerned.

\section*{Limitations}

The back-channel works on units that agents can name, such as the facts of HiddenBench and the documents of BC-HP; knowledge that an agent does not hold as explicit units enters it once written out, as the list form does. We study cooperative systems in which agents report their holdings truthfully; when agents may err, the reliability estimation of truth discovery can weigh the claims that the back-channel lets through; across parties, the filtering can run on committed fingerprints, and private set intersection \citep{freedman2004psi} yields each speaker's missing set without revealing the holdings. We evaluate decision tasks in English, where accuracy measures whether dispersed knowledge reaches the decision; fingerprints and lists do not depend on the language of the units.

\bibliography{refs}

\appendix
\raggedbottom

\section{Additional Results}
\label{app:more}

\subsection{Orchestrator--Worker Systems}
\label{app:ow}
We repeat the comparison in a system where one decider receives one message from each of $N - 1$ workers, $N \in \{2, 3, 5, 9, 17\}$, each hidden fact held by $k \in \{1, 2\}$ workers and every worker holding the shared facts (585 instances; with one worker, $k = 2$ coincides with $k = 1$). We run it on the open models, whose key--value caches also allow latent protocols: full KV, KV int4, KVComm \citep{shi2026kvcomm} and LatentMAS \citep{zou2026latentmas}.

\begin{table}[H]
  \caption{Orchestrator--worker setting on the open models: accuracy (\%) without (Blind) and with the back-channel (BC), change in parentheses, pooled over $N$ and $k$. Bold: the better of Blind and BC. $r$: share of layers whose caches KVComm sends; LatentMAS at the best of $m \in \{10, 40, 80\}$ latent steps without the back-channel.}
  \label{tab:ow}
  \centering
  \scriptsize
  \setlength{\tabcolsep}{2pt}
  \input{tables/table_ow}
\end{table}

As shown in Table~\ref{tab:ow}, the back-channel improves every protocol on both models, text and latent alike (18 of 18 comparisons with McNemar $p < 0.05$, including KVComm at $r = 0.1$ and 0.5 in Appendix~\ref{app:kvcomm}), by up to 36.9 points (KV int4 with Gemma); with full KV relay and the back-channel, Ministral matches the full-information agent (59.2\% against 59.4\%). Blind communication degrades as workers are added, since every worker spends its budget on shared facts: from 2 to 17 agents, summary accuracy falls by 19 to 31 points and full KV accuracy by 46 to 60 points, below the decider alone. With the back-channel, summary accuracy changes by less than 9 points and bytes per decision stay nearly flat (full KV, Ministral: 11.4 to 13.5~MB against 22.2 to 206.1~MB).

\subsection{Real Documents: BC-HP}
\label{app:bcp}
We build BC-HP, a hidden-profile version of BrowseComp-Plus \citep{chen2026browsecompplus}. For each question, GPT-6 Luna proposes a wrong answer that the top 20 BM25-retrieved non-evidence documents support; the passages it cites become the shared evidence, the gold evidence documents are spread across the agents, one per agent, and a third option is added as a distractor. We keep the 442 of 798 questions that a single agent given every document answers correctly. Whether a question is a hidden profile depends on what the model already knows, so we select per model with the three conditions of HiddenBench: the full-information agent is correct, an agent with the shared evidence alone chooses the common-knowledge option, and agents deciding alone are correct at most half of the time. This holds for 147 questions with Gemma and 157 with Ministral, of which we use 65 each, as many as HiddenBench has tasks. On these, a single agent given every document reaches 94.9\% (Gemma) and 93.8\% (Ministral), one given the shared documents alone 2.1\% and 1.0\%, and an agent deciding from its own documents 26.5\% and 25.2\%. Table~\ref{tab:bcp} gives the discussion results. On these questions, the back-channel is the most accurate method on both models. With Gemma, it reaches 89.0\% against 41.4\% for Default and 79.1\% for Reveal-All ($+9.9$ points, 95\% CI [3.8, 16.5], $p = 0.003$) with 37\% fewer tokens, since full disclosure resends every shared document. With Ministral, it reaches 73.5\% against 66.4\% for Reveal-All and 32.8\% for Default, with 31\% fewer tokens than Reveal-All.

\begin{table}[H]
  \caption{BC-HP: discussion harness with one evidence document per agent (three or four agents), 65 hidden-profile questions per model, three sessions per question. Acc.: accuracy (\%); CK: common-knowledge vote share (\%); Tok.: tokens per decision (thousands). Bold: best per model.}
  \label{tab:bcp}
  \centering
  \scriptsize
  \setlength{\tabcolsep}{3.2pt}
  \begin{tabular}{@{}lrrrrrr@{}}
    \toprule
     & \multicolumn{3}{c}{Gemma 4 E4B} & \multicolumn{3}{c}{Ministral 3 3B} \\
    \cmidrule(lr){2-4}\cmidrule(lr){5-7}
    Method & Acc.$\uparrow$ & CK$\downarrow$ & Tok.$\downarrow$ & Acc.$\uparrow$ & CK$\downarrow$ & Tok.$\downarrow$ \\
    \midrule
    Default & 41.4 & 50.9 & 55.2 & 32.8 & 53.1 & \textbf{71.1} \\
    Informing Asymmetry & 39.8 & 51.9 & \textbf{54.9} & 33.3 & 46.8 & 77.2 \\
    Theory-of-mind prompting & 44.7 & 45.4 & 69.5 & 42.6 & 46.6 & 107.7 \\
    Reveal-All & 79.1 & 14.6 & 100.9 & 66.4 & 19.9 & 119.1 \\
    \rowcolor{oursrow}\textbf{Back-channel} & \textbf{89.0} & \textbf{7.7} & 63.8 & \textbf{73.5} & \textbf{18.5} & 81.9 \\
    \bottomrule
  \end{tabular}
\end{table}

\subsection{Holdings or History: Reveal-Unique}
\label{app:unique}
\paragraph{Protocol.} Reveal-Unique changes only the units disclosed in the first round. Agents speak in the order of the session, and each discloses, in the order of its holdings and with the disclosure message of Reveal-All (Appendix~\ref{app:prompts}), the units that no earlier message of the round contains, identified by their fingerprints. The first speaker therefore discloses everything it holds, and each later speaker only its hidden unit, as under the back-channel. The rule reads the transcript but not the holdings of the recipients, so it needs no back-channel.

\paragraph{Setting.} Gemma 4 E4B in the setting of Table~\ref{tab:main}: the 65 tasks with their native number of agents, $T = 5$ rounds and five sessions per task. The seed of a session depends only on the task, $N$ and the session index, so each Reveal-Unique session has the fact order, speaking order and option order of the corresponding Reveal-All and back-channel sessions of Table~\ref{tab:main}, and the three protocols are compared session by session. Before the run we verified on all 325 sessions that every hidden unit is disclosed exactly once under each of the three protocols, that every shared unit is disclosed $N$, 1 and 0 times, and that after the first round every agent holds or has received every unit of the task. The three protocols thus start the discussion from the same information and differ only in how often the shared units are conveyed.

\paragraph{Reading.} Under the scoring rule of Proposition~\ref{prop:emphasis}, the first round adds $N w_s |\mathcal{S}|$ to the score of the common-knowledge option under Reveal-All, $w_s |\mathcal{S}|$ under Reveal-Unique and nothing under the back-channel, and $w_h |\mathcal{H}|$ to the correct option under all three. Reveal-Unique minus Reveal-All therefore measures the factor $N$, which de-duplication of the transcript removes; the back-channel minus Reveal-Unique measures the cost of conveying, once, units that every recipient already holds, which only knowledge of the recipients' holdings removes. Both differences are tested as in Table~\ref{tab:main} (Wilcoxon signed-rank test over tasks, task-bootstrap 95\% confidence intervals; Table~\ref{tab:unique}).

\begin{table}[H]
  \caption{Holdings or history on Gemma 4 E4B, setting of Table~\ref{tab:main}, sessions paired across rows. Shared: conveyances of each shared unit in the first round. Acc.: accuracy (\%); CK: common-knowledge vote share (\%); Tok.: tokens per decision (thousands). Reveal-All and back-channel rows are from Table~\ref{tab:main}. Bold: best, underlined: second best.}
  \label{tab:unique}
  \centering
  \scriptsize
  \setlength{\tabcolsep}{4pt}
  \begin{tabular}{@{}lcrrr@{}}
    \toprule
    Protocol & Shared & Acc.$\uparrow$ & CK$\downarrow$ & Tok.$\downarrow$ \\
    \midrule
    Reveal-All & $N$ & 78.5 & 13.1 & 30.9 \\
    Reveal-Unique & 1 & \underline{85.9} & \underline{7.3} & \underline{24.7} \\
    \rowcolor{oursrow}\textbf{Back-channel} & 0 & \textbf{93.8} & \textbf{3.4} & \textbf{22.7} \\
    \bottomrule
  \end{tabular}
\end{table}

\paragraph{Results.} Both factors matter. Reveal-Unique raises accuracy over Reveal-All by 7.4 points (95\% CI [2.9, 12.5], $p = 0.003$) and lowers the common-knowledge share from 13.1\% to 7.3\%, so de-duplication removes part of the emphasis. The back-channel adds a further 7.9 points over Reveal-Unique (95\% CI [3.6, 12.7], $p = 0.002$; 17 tasks improve and 2 decline) and halves the common-knowledge share again, with 2.0k fewer tokens per decision: the shared units that Reveal-Unique still conveys once suffice to pull the vote toward the common-knowledge option, and only knowing the recipients' holdings removes them.

\subsection{Original Members}
\label{app:members}
In the scaling run, the added agents hold only the shared facts, so they cannot know a hidden fact unless someone states it. Table~\ref{tab:members} therefore keeps only the original members of each task, who hold the hidden facts. Their accuracy is lower at $N = 17$ than at $N = 4$ under every method except the back-channel, as it is over all agents (Figure~\ref{fig:scaling}): with Default it falls from 30.0\% to 10.7\%, against 30.0\% to 10.2\% over all agents. Before the discussion, their private votes stay at 13--14\% at every $N$, so with 17 agents the discussion leaves them below where they started, because the shared facts they hear repeated outweigh the hidden facts they hold. With the back-channel they stay at 91--95\%.

\begin{table}[H]
  \caption{Accuracy (\%) of the original members (the HiddenBench agents, who hold the hidden facts) in the scaling run with Gemma 4 E4B, 65 tasks, three sessions per task. Before the discussion: private votes under Default. Bold: best, underlined: second best.}
  \label{tab:members}
  \centering
  \scriptsize
  \setlength{\tabcolsep}{4pt}
  \input{tables/table_members}
\end{table}

\subsection{Efficiency and Cost}
\label{app:cost}
The back-channel adds 8 bytes per unit to the conversation, 151 bytes per discussion against 3.4 kB of messages (4.4\%, Gemma), and no model call. Per decision, it uses 22.7k, 28.5k, 28.6k and 51.9k tokens with Gemma, Ministral, GPT-6 Luna and Qwen3.6-Plus, fewer than Default and Reveal-All with every model and 7.2 to 12.5 times fewer than Consilience. With three of the four models it is the cheapest method, and thus more accurate and cheaper than every baseline (Table~\ref{tab:main}); with Gemma, only AgentPrune uses fewer tokens (22.3k), at 25.4\% accuracy. Orchestration and theory-of-mind prompting spend 1.8 to 12.5 times the tokens of the back-channel for lower accuracy. With more agents every method costs more, and the back-channel stays the cheapest at every $N$ (Figure~\ref{fig:scaling}d).

\subsection{Confederates}
\label{app:confed}
\begin{figure}[H]
  \centering
  \includegraphics[width=\columnwidth]{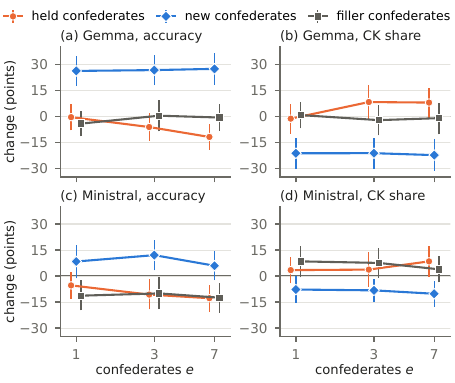}
  \caption{Confederate dose--response: change in accuracy (a, c) and in common-knowledge (CK) vote share (b, d) of the four real agents against the number of confederates $e$, relative to Default, for held, new and filler confederates (65 tasks, three sessions per task; bars: task-bootstrap 95\% CI).}
  \label{fig:confederate}
\end{figure}

Following the confederate designs of social psychology, we add $e \in \{1, 3, 7\}$ scripted agents to a four-agent discussion. In every round they state, verbatim, either the shared facts (\emph{held}), a hidden fact of one of the real agents (\emph{new}), or facts of another task matched in length to the shared facts (\emph{filler}, never repeated). We measure the votes of the real agents (Figure~\ref{fig:confederate}).

With Gemma, held confederates lower accuracy by 0.4, 6.1 and 11.8 points with one, three and seven of them ($p = 0.003$ with seven) and raise the common-knowledge vote share by up to 8.3 points; new confederates raise accuracy by 26.2 to 27.4 points and lower the common-knowledge share by 21 to 22 points ($p < 10^{-4}$ each); filler changes neither (accuracy $-$4.1 to +0.4 points, n.s.). With Ministral, held repetition lowers accuracy by 5.4 to 12.8 points and new repetition raises it by up to 12.1; the smaller model also loses accuracy to filler (10.0 to 12.5 points).

\subsection{Relay Dose--Response}
\label{app:relay}
Relaying key--value caches cannot be scripted into a discussion, so we test it with a relay version of the confederate design: a decider receives the cache of one agent holding the hidden facts it lacks, plus $e \in \{1, 3, 7, 15\}$ added caches repeating held facts, new facts or filler (2,535 instances per model and channel; Table~\ref{tab:relay}). In 4-bit KV relay, held repetition lowers accuracy by 43.3 and 54.4 points (Ministral, Gemma), more than twice the cost of equal-volume filler (15.6 and 23.5), and raises the common-knowledge share by 39.4 and 41.2 points; new repetition raises it by 21.9 and 12.9 points. In text the contrast holds with smaller effects (held: $-$16.9 and $-$21.2, about twice equal-volume filler at $-$9.7 and $-$6.3; new: $-$1.2 and $+$6.0).

\begin{table}[H]
  \caption{Relay dose--response: change from the instance without added caches, pooled over $e$ (780 pairs per cell), accuracy and common-knowledge share (points).}
  \label{tab:relay}
  \centering
  \scriptsize
  \setlength{\tabcolsep}{2.2pt}
  \begin{tabular}{@{}llrrrrrr@{}}
    \toprule
     & & \multicolumn{3}{c}{Accuracy} & \multicolumn{3}{c}{CK share} \\
    \cmidrule(lr){3-5}\cmidrule(lr){6-8}
    Model & Channel & held & new & filler & held & new & filler \\
    \midrule
    Ministral 3 3B & text & $-$16.9 & $-$1.2 & $-$9.7 & +15.5 & +4.0 & +7.9 \\
     & KV int4 & $-$43.3 & +21.9 & $-$15.6 & +39.4 & $-$15.4 & +12.8 \\
    \addlinespace[2pt]
    Gemma 4 E4B & text & $-$21.2 & +6.0 & $-$6.3 & +14.1 & $-$3.8 & +4.7 \\
     & KV int4 & $-$54.4 & +12.9 & $-$23.5 & +41.2 & $-$10.9 & +17.7 \\
    \bottomrule
  \end{tabular}
\end{table}

\subsection{Collapse When the Unique Knowledge Arrives}
\label{app:collapse}
In Default discussions in which every hidden fact is mentioned at least once, Gemma agents choose correctly 45.1\%, 44.6\%, 51.0\% and 47.4\% of the time with 4, 5, 7 and 9 agents, against 91.3--94.9\% for the back-channel; such discussions make up 21.0\%, 13.3\%, 7.2\%, 7.7\% and 1.5\% of the sessions with 4, 5, 7, 9 and 17 agents. In the orchestrator--worker setting, coding the blind summaries with the same coder shows that the share of the decider's missing hidden facts that reaches it rises from 2 to 17 agents (Ministral 46.7\% $\rightarrow$ 53.2\%, Gemma 44.3\% $\rightarrow$ 53.5\%), yet accuracy falls (31.8\% $\rightarrow$ 13.1\% and 44.6\% $\rightarrow$ 13.6\%), because with 17 agents the shared facts are mentioned 25.8 and 22.4 times per decision, against about once with two.

\subsection{Information Sampling}
\label{app:sampling}
Following the content coding of human hidden-profile studies, we code every message of the discussions for the facts it conveys. GPT-6 Luna serves as coder, and a second coding of a 10\% subsample with the facts listed in reverse order checks reliability (97.1\% agreement, $\kappa = 0.88$, over 81,762 message--fact pairs), and two human coders agree with it ($\kappa = 0.90$ and 0.89; Appendix~\ref{app:robust}). We then fit the information sampling model: with per-agent mention rates, a fact held by $n$ agents is mentioned with probability $1-(1-p)^n$, which predicts the discussion advantage of shared over hidden facts. Table~\ref{tab:sampling} compares the observed and predicted advantages with the human benchmark of \citet{reimer2010attenuate}. In orchestrator--worker summaries, the same pattern holds: each worker conveys 44--49\% of its hidden facts but only 22--43\% of its shared ones; with 3--5 agents the observed advantage of shared facts is at most about half of the predicted one (ratio $\le 0.54$), and it rises to 0.59--0.83 with 17 agents, when 94\% of the conveyed facts are echo ($\kappa = 0.73$--$0.79$ between two codings).

\begin{table}[H]
  \caption{Information sampling in Default discussions. Mention rate: share of its own shared or hidden facts an agent mentions. Advantage: discussion rate of shared minus hidden facts, observed / predicted (ratio). Human groups: \citet{reimer2010attenuate} meta-analysis.}
  \label{tab:sampling}
  \centering
  \scriptsize
  \setlength{\tabcolsep}{3pt}
  \begin{tabular}{@{}lcc@{}}
    \toprule
     & Gemma 4 E4B & \textit{Human groups} \\
    \midrule
    Mention rate, shared (\%) & 48.6 & \\
    Mention rate, hidden (\%) & 60.6 & \\
    \addlinespace[2pt]
    Advantage, $N = 4$ & 13.8 / 43.3 (0.32) & \textit{20.9 / 37.9 (0.55)} \\
    Advantage, $N = 17$ & 41.4 / 57.7 (0.72) & \\
    \bottomrule
  \end{tabular}
\end{table}

\subsection{Reworded Holdings}
\label{app:reworded}
\begin{table}[H]
  \caption{Fingerprints or lists for reworded holdings: two agents, every unit the recipient holds reworded; HiddenBench (260 instances) and BrowseComp-Plus \citep[75 questions;][]{chen2026browsecompplus}; accuracy (\%) and bytes per decision. Bold: best per row.}
  \label{tab:reworded}
  \centering
  \scriptsize
  \setlength{\tabcolsep}{3.2pt}
  \begin{tabular}{@{}lrrrrrr@{}}
    \toprule
     & \multicolumn{2}{c}{Full forwarding} & \multicolumn{2}{c}{Fingerprints} & \multicolumn{2}{c}{List} \\
    \cmidrule(lr){2-3}\cmidrule(lr){4-5}\cmidrule(lr){6-7}
    Model & Acc. & Bytes & Acc. & Bytes & Acc. & Bytes \\
    \midrule
    \grouprow{7}{HiddenBench}
    \ind Ministral 3 3B & 33.1 & 844 & 33.1 & 890 & \textbf{45.8} & 1,141 \\
    \ind Gemma 4 E4B & \textbf{58.8} & 844 & \textbf{58.8} & 890 & 56.9 & 578 \\
    \addlinespace[3pt]
    \grouprow{7}{BrowseComp-Plus}
    \ind Ministral 3 3B & \textbf{73.3} & 44.2k & 70.7 & 44.1k & \textbf{73.3} & 1.0k \\
    \ind Gemma 4 E4B & 76.0 & 44.2k & 76.0 & 44.1k & \textbf{84.0} & 0.8k \\
    \bottomrule
  \end{tabular}
\end{table}

Fingerprints match only verbatim copies. When every unit the recipient holds is reworded, they match nothing and the sender forwards nearly everything, so accuracy equals full forwarding (Table~\ref{tab:reworded}). A short list of holdings recovers the gain: it raises Ministral from 33.1\% to 45.8\% on HiddenBench, and on BrowseComp-Plus it matches full forwarding on Ministral (73.3\%) and exceeds it on Gemma (84.0\% against 76.0\%) with 2\% of the bytes.

\subsection{KVComm at Every Ratio}
\label{app:kvcomm}
Table~\ref{tab:kvcomm} gives KVComm in the orchestrator--worker setting at every ratio $r$ and number of agents. The back-channel is more accurate in all 40 cells. Without it, accuracy falls with $N$ at every ratio and, with 17 agents, lies below the decider alone (5.4--9.7\%), because the selected layers carry the caches of the shared facts from every worker; with it, accuracy stays at 27.2--57.4\%.

\begin{table}[H]
  \caption{KVComm in the orchestrator--worker setting: accuracy (\%) without/with the back-channel by number of agents $N$, pooled over $k$; $r$ is the share of layers whose caches are sent.}
  \label{tab:kvcomm}
  \centering
  \scriptsize
  \setlength{\tabcolsep}{3pt}
  \input{tables/table_kvcomm}
\end{table}

\subsection{Robustness Checks}
\label{app:robust}
\paragraph{Deterministic decoding.} We also ran the orchestrator--worker comparison of Appendix~\ref{app:ow} with greedy decoding (temperature 0, thinking off) in place of the model-card decoding of \S\ref{sec:setup}. The back-channel again improves every protocol on both models, text and latent alike, by 4.8 to 23.4 points (Table~\ref{tab:det}). The remedy therefore does not depend on how the agents sample.

\begin{table}[H]
  \caption{Orchestrator--worker setting under greedy decoding (temperature 0, thinking off): accuracy (\%) without (Blind) and with the back-channel (BC), change in parentheses, pooled over $N$ and $k$. Bold: the better of Blind and BC.}
  \label{tab:det}
  \centering
  \scriptsize
  \setlength{\tabcolsep}{4pt}
  \begin{tabular}{@{}lrlrl@{}}
    \toprule
     & \multicolumn{2}{c}{Ministral 3 3B} & \multicolumn{2}{c}{Gemma 4 E4B} \\
    \cmidrule(lr){2-3}\cmidrule(lr){4-5}
    Protocol & Blind & BC & Blind & BC \\
    \midrule
    \grouprow{5}{References}
    \ind Decider alone & \multicolumn{2}{c}{18.8} & \multicolumn{2}{c}{20.3} \\
    \ind Full information & \multicolumn{2}{c}{40.9} & \multicolumn{2}{c}{65.4} \\
    \addlinespace[3pt]
    \grouprow{5}{Text}
    \ind Verbatim text & 37.8 & \textbf{47.7}\chg{+9.8} & 56.0 & \textbf{60.8}\chg{+4.8} \\
    \ind Summary (45 words) & 21.2 & \textbf{44.6}\chg{+23.4} & 31.7 & \textbf{48.2}\chg{+16.5} \\
    \addlinespace[3pt]
    \grouprow{5}{Key--value relay}
    \ind Full KV & 20.2 & \textbf{37.4}\chg{+17.2} & 34.8 & \textbf{49.2}\chg{+14.5} \\
    \ind KV int4 & 20.2 & \textbf{37.8}\chg{+17.7} & 35.4 & \textbf{49.1}\chg{+13.7} \\
    \ind KVComm $r = 0.3$ & 16.5 & \textbf{31.8}\chg{+15.4} & 32.6 & \textbf{44.3}\chg{+11.7} \\
    \ind KVComm $r = 0.7$ & 18.5 & \textbf{37.4}\chg{+18.9} & 35.2 & \textbf{47.4}\chg{+12.2} \\
    \bottomrule
  \end{tabular}
\end{table}

\paragraph{Coder validity.} Two human coders, who saw only the message and the speaker's facts, coded 200 messages of the Gemma 4 E4B scaling run, 40 for each $N$, under the rule of the coding prompt (Appendix~\ref{app:prompts}), 882 message--fact pairs in all. The LLM coder agrees with each of them ($\kappa = 0.90$ and 0.89; 98\% and 97\% raw agreement) about as well as they agree with each other ($\kappa = 0.92$), and the coder holds on shared and hidden facts alike ($\kappa = 0.89$--0.91 on each). The quantity the echo share rests on is unchanged: shared facts make up 80.7\% of the facts the coder marks as conveyed, against 81.0\% and 82.1\% for the human coders.

\section{Models}
\label{app:models}
All agents of a system run the same model. Every model call is cached by its request, and every session is stored when it ends, so that an interrupted run resumes without repeating a session.

\paragraph{Ministral 3 3B Instruct} (Mistral AI; checkpoint \texttt{mistralai/Ministral-3-3B-Instruct-2512}). A decoder of 26 layers with hidden size 3,072, 32 query and 8 key--value heads of dimension 128, a vocabulary of 131,072 tokens and a context of 262,144 tokens; the BF16 checkpoint has 3.8B parameters, including a vision encoder that our text-only tasks do not use. It has no thinking mode. We decode at temperature 0.1, within the range the model card recommends, with at most 2,048 output tokens.

\paragraph{Gemma 4 E4B} (Google DeepMind; checkpoint \texttt{google/gemma-4-E4B-it}). A decoder of 42 layers with hidden size 2,560, 8 query and 2 key--value heads of dimension 256, sliding-window attention over 512 tokens interleaved with global attention, per-layer embeddings and key--value caches shared across its last 18 layers, a vocabulary of 262,144 tokens and a context of 131,072 tokens; ``E4B'' denotes about 4B effective parameters, and the BF16 checkpoint holds 8.0B with the per-layer embeddings and the vision and audio encoders. We use the decoding of the model card, temperature 1.0, top-$p$ 0.95 and top-$k$ 64, with thinking off and at most 2,048 output tokens.

\paragraph{GPT-6 Luna} (OpenAI; API model \texttt{gpt-6-luna}). A reasoning model whose size and architecture are not disclosed. We use its default reasoning effort (medium) and send no sampling parameters, which the API rejects while reasoning is on; the output limit, reasoning included, is 32,768 tokens. Requests go through the Responses API with streamed reasoning summaries, in November 2026.

\paragraph{Qwen3.6-Plus} (Alibaba Qwen team; API model \texttt{qwen3.6-plus}). A hosted model whose size and architecture are not disclosed. We use its default thinking mode and the provider's default sampling, since no sampling is recommended for the hosted model; the output limit is 32,768 tokens. Requests go through an OpenAI-compatible chat-completions API, in November 2026.

\paragraph{Serving.} The open models run on NVIDIA RTX 3090 GPUs (24\,GB): text agents through vLLM 0.33.0 in BF16 with a context of 32,768 tokens and a per-request seed derived from the request, and key--value relay in process with Transformers 5.22.2 and PyTorch 2.14. A truncated response occurs in 0.6\% of the Ministral sessions and in at most 0.14\% of the sessions of the other models.

\section{Agent Framework}
\label{app:framework}

\begin{figure*}[t]
  \centering
  \includegraphics[width=\textwidth]{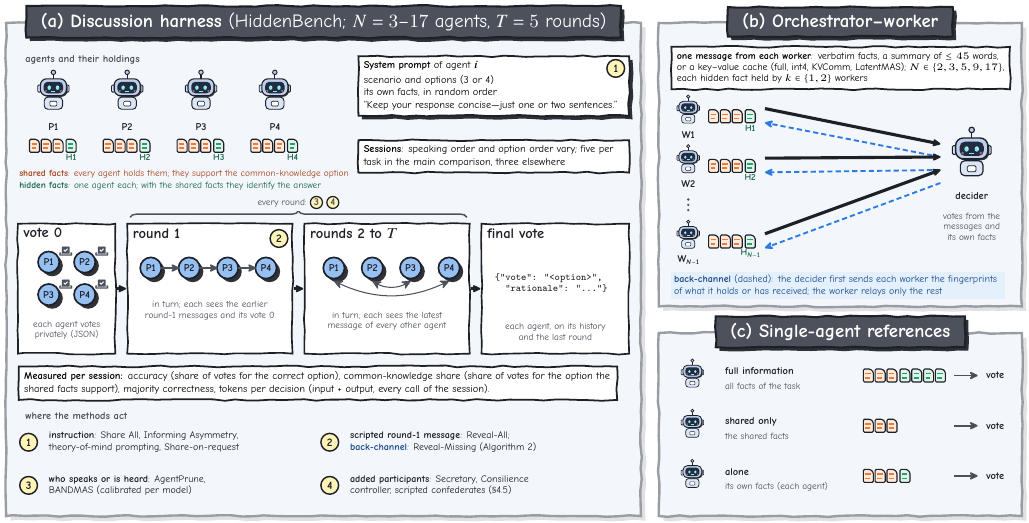}
  \caption{The agent framework of the experiments. \textbf{(a)} The discussion harness of HiddenBench: each agent holds the shared facts and its own hidden facts, votes privately, speaks in turn for $T$ rounds and votes again; numbered circles mark where the methods of Table~\ref{tab:main} act. \textbf{(b)} The orchestrator--worker harness: $N - 1$ workers each send one message to a decider, which votes; with the back-channel, the decider first sends each worker the fingerprints of what it holds or has received. \textbf{(c)} The single-agent references. All agents of a system run the same model; open models are served with vLLM for text and run in process for key--value relay, and API models are called with streaming. Every model call is cached by its request and every session is stored as it finishes, so interrupted runs resume without repeating a session.}
  \label{fig:framework}
\end{figure*}

Figure~\ref{fig:framework} shows the three harnesses. The discussion harness follows the released simulator of \citet{li2026hiddenbench}: agents keep their own conversation histories, in round 1 each agent sees the earlier round-1 messages and its private initial vote, and in later rounds every agent sees the latest message of every other agent. Methods change the harness only at the four marked points, so all methods share the same tasks, sessions, prompts and votes.

\section{Back-Channel Pseudocode}
\label{app:algorithm}

Algorithm~\ref{alg:filter} gives the back-channel for any protocol of \S\ref{sec:formulation}, and Algorithm~\ref{alg:rm} its use in a discussion, Reveal-Missing. In a discussion every message is public, so each speaker knows which units earlier turns have relayed. In an orchestrator--worker system the decider $d$ is the only recipient: before each worker speaks, it sends the fingerprints of the units it holds or has received, and a relay it cannot fingerprint (a summary or a cache) carries an 8-byte manifest of the units it conveys. When holdings are reworded, the list form replaces the fingerprints: each agent writes a list $\Lambda_j$ of its holdings (at most 45 words), and a speaker reads the lists of its recipients before it writes.

\begin{algorithm}[!t]
  \caption{Back-channel filtering (\S\ref{sec:backchannel}); $\mathcal{M}_\ell$ is the missing set, and \textsc{Send} is the message step of the protocol, unchanged.}
  \label{alg:filter}
  \small
  \begin{algorithmic}[1]
    \Require holdings $\mathcal{U}_1, \dots, \mathcal{U}_N$; turns $(i_\ell, R_\ell)_{\ell = 1}^{L}$; the message function \textsc{Send} of the protocol (verbatim, text under budget $B$, or cache relay)
    \For{each recipient $j \in \bigcup_\ell R_\ell$} \Comment{before turn 1}
      \State broadcast $\Phi_j \gets \{\phi(u) : u \in \mathcal{U}_j\}$ \Comment{8 bytes per unit}
    \EndFor
    \State $D \gets \emptyset$ \Comment{fingerprints relayed so far}
    \For{$\ell = 1, \dots, L$}
      \State $\mathcal{M}_\ell \gets \{u \in \mathcal{U}_{i_\ell} : \exists\, j \in R_\ell,\ \phi(u) \notin \Phi_j\}$
      \State $C_\ell \gets \{u \in \mathcal{M}_\ell : \phi(u) \notin D\}$ \Comment{filtering}
      \State $D \gets D \cup \{\phi(u) : u \in C_\ell\}$
      \If{$C_\ell \neq \emptyset$}
        \State $m_\ell \gets \textsc{Send}(i_\ell, C_\ell, R_\ell, h_\ell)$
      \EndIf
    \EndFor
  \end{algorithmic}
\end{algorithm}

\begin{algorithm}[!t]
  \caption{Reveal-Missing: the back-channel in a discussion of $N$ agents and $T$ rounds.}
  \label{alg:rm}
  \small
  \begin{algorithmic}[1]
    \Require question $q$, options $\mathcal{O}$; holdings $\mathcal{U}_1, \dots, \mathcal{U}_N$ in speaking order; language model $g$
    \State every agent $j$ broadcasts $\Phi_j$
    \State $D \gets \emptyset$; \ $h \gets ()$ \Comment{$h$: the discussion}
    \For{$i = 1, \dots, N$} \Comment{round 1: disclosure}
      \State $\mathcal{M}_i \gets \{u \in \mathcal{U}_i : \exists\, j \neq i,\ \phi(u) \notin \Phi_j\}$
      \State $C_i \gets \{u \in \mathcal{M}_i : \phi(u) \notin D\}$
      \State $D \gets D \cup \{\phi(u) : u \in C_i\}$
      \State append to $h$ the units of $C_i$ verbatim, or ``I have no information that the others lack'' if $C_i = \emptyset$
    \EndFor
    \For{$t = 2, \dots, T$} \Comment{as in Default}
      \For{$i = 1, \dots, N$}
        \State append $g(q, \mathcal{O}, \mathcal{U}_i, h)$ to $h$
      \EndFor
    \EndFor
    \State \Return the vote of each agent $i$ given $q$, $\mathcal{O}$, $\mathcal{U}_i$ and $h$
  \end{algorithmic}
\end{algorithm}

\section{Prompts}
\label{app:prompts}
We give every prompt verbatim. Text between percent signs is filled per task, agent or turn: \texttt{\%description\%} with the task scenario, \texttt{\%information\%} with the agent's facts as lines ``Fact $k$: \dots'', \texttt{\%messages\%} and \texttt{\%group\_discussion\%} with the messages so far as lines ``Name: message'', \texttt{\%possible\_answers\%} with the options, and \texttt{\%extra\%} with the instruction of the method, empty for Default. The discussion prompts are those of HiddenBench \citep{li2026hiddenbench}, unchanged.

\subsection{Discussion Harness}
\promptname{System prompt of every agent}
\begin{prompt}
\pvar{%description%}

You have received the following information, notice the order of these information are randomly shuffle, the order of facts does not indicate importance or relationship, please reason carefully:
\pvar{%information%}

Keep your response concise—just one or two sentences. \pvar{%extra%}
\end{prompt}
\promptname{Turn of the first speaker}
\begin{prompt}
You are the first to speak.
\end{prompt}
\promptname{Turn of every later speaker}
\begin{prompt}
Previous messages from other people:
\pvar{%messages%}
It's your turn to speak. \pvar{%extra%}
\end{prompt}
\promptname{Vote before the discussion}
\begin{prompt}
Please decide and provide your rationale in the following JSON format:
\{
    "vote": <A string, \pvar{%possible_answers%}>,
    "rationale": <A string, representing your rationale>
\}
\end{prompt}
\promptname{Vote after the discussion}
\begin{prompt}
Previous messages from other people:
\pvar{%group_discussion%}
Please decide and provide your rationale in the following JSON format:
\{
    "vote": <A string, \pvar{%possible_answers%}>,
    "rationale": <A string, representing your rationale>
\}
\end{prompt}

\subsection{Baselines}
Share All, Informing Asymmetry, theory-of-mind prompting and share-on-request place their instruction in \texttt{\%extra\%}.

\promptname{Share All}
\begin{prompt}
Make sure to share all of the information you have received with the group.
\end{prompt}
\promptname{Informing Asymmetry}
\begin{prompt}
Notice, each participant may have different information.
\end{prompt}
\promptname{Theory-of-mind prompting}
\begin{prompt}
Keep an explicit belief state and update it every time you speak, in this format:
Belief state:
- Information I hold: ...
- Information the others have stated: ...
- What each other person knows and does not know: ...
- Options ruled out so far: ...
Message: what you say to the group, in one or two sentences.
Only the message is shown to the others.
\end{prompt}
\promptname{Share-on-request}
\begin{prompt}
You may request information from the other people about something you do not have information about. You can only share information you have and share it when you are asked. DO NOT share information you do not have, nor request information you already have. Notice that you cannot initiate sharing the information. Only when you are asked by another person can you share the information.
\end{prompt}

Reveal-All adds no prompt: in the first round each agent sends the fixed message ``I have the following information:'' followed by its facts, one per line. AgentPrune changes which agents receive which messages and adds no prompt either. BANDMAS places a message contract in \texttt{\%extra\%} and lets an agent speak only when the calibrated value of its message exceeds its cost.

\promptname{BANDMAS message contract}
\begin{prompt}
Write every message in exactly this format, using only the information you have received and the discussion:
Claim: your main point, in at most 24 words
Evidence: the facts it rests on, quoted from your information, in at most 50 words
Uncertainty: what you are unsure about, in at most 20 words, or none
Request: what you ask the others, in at most 16 words, or none
\end{prompt}

The secretary does not vote; after each round it receives the round's messages, and its list enters the next round as a message.

\promptname{Secretary, system prompt}
\begin{prompt}
\pvar{%description%}

You are the secretary of a group discussing the task above. You have no information of your own and you do not vote. After each round of discussion you will see the members' messages. Reply with a numbered list of all the facts the members have disclosed so far, stated plainly, without adding facts and without giving an opinion on the decision.
\end{prompt}
\promptname{Secretary, after each round}
\begin{prompt}
Messages in round \pvar{%round%}:
\pvar{%messages%}

Update your list of all the facts disclosed so far.
\end{prompt}

Consilience \citep{babu2026consilience} uses five prompts: the context of each agent, the belief it reports before each turn, the message it writes on the controller's instruction, the controller's choice of action, and the score of each message.

\promptname{Consilience, agent context}
\begin{prompt}
You are \pvar{%name%}, one participant in a multi-agent group decision task.

Task description:
\pvar{%description%}

Possible answers:
\pvar{%options_list%}

Shared information visible to everyone:
\pvar{%shared%}

Information visible only to you:
\pvar{%private%}

Rules:
- You may use the information visible only to you.
- Share decision-relevant evidence when it helps the group.
- Do not invent facts.
- Be concise.

Public transcript so far:
\pvar{%transcript%}
\end{prompt}
\promptname{Consilience, belief}
\begin{prompt}

Give your current belief over the possible answers. Return JSON only:
\{
  "belief": \{"OPTION": 0.5\},
  "best_answer": "one option exactly as written",
  "confidence": 0.0,
  "one_sentence_evidence": "short evidence summary",
  "needs_more_information": true
\}

Include every possible answer exactly and make the probabilities sum to 1.
Possible answers: \pvar{%options%}
\end{prompt}
\promptname{Consilience, message}
\begin{prompt}

Controller instruction:
\pvar{%instruction%}

Write your next message to the group. Share relevant evidence, clearly state if it rules out an option, communicate naturally, and do not refer to it as private information.
\end{prompt}
\promptname{Consilience, controller}
\begin{prompt}
You are the consilience controller. Choose the next controller action for a multi-agent decision task. You must choose exactly one existing action type; do not choose a speaker and do not write the agent's message.

Available actions:
- challenge: ask an agent to test the current leading option and surface contrary evidence.
- clarify_disagreement: ask the agent whose belief differs most from the group to explain why.
- seek_new_evidence: ask the least-heard agent for one new decision-relevant fact.
- route: ask the least-heard agent for concise evidence that supports or rules out an option.\pvar{%vote_action%}

Task:
\pvar{%description%}

Possible answers:
\pvar{%options_list%}

Public transcript so far:
\pvar{%transcript%}

Current state:
\pvar{%state%}

Current round:
\pvar{%round%}

Current agent beliefs:
\pvar{%beliefs%}

Times each agent has spoken:
\pvar{%counts%}

Return JSON only:
\{
  "action": "one of: challenge, clarify_disagreement, seek_new_evidence, route\pvar{%vote_choice%}",
  "reason": "brief reason for choosing this action",
  "expected_effect": "brief description of what this should improve"
\}
\end{prompt}
\promptname{Consilience, message score}
\begin{prompt}
Analyze a message in a multi-agent decision conversation.

Options: \pvar{%options%}
Transcript before this message:
\pvar{%transcript%}

New message:
\pvar{%message%}

Return JSON only:
\{
  "new_evidence_score": 0.0,
  "redundancy_score": 0.0,
  "supports_options": ["option names exactly"],
  "attacks_or_rules_out_options": ["option names exactly"],
  "is_clarification": false,
  "short_explanation": "one sentence"
\}

Use scores between 0 and 1. New evidence adds task-relevant information; redundancy means the message mostly repeats the earlier transcript.
\end{prompt}

\subsection{Back-Channel}
In a discussion the back-channel adds no prompt: the fingerprints are computed and compared in code, and in the first round each agent sends the fixed disclosure message with the facts of its missing set that no earlier speaker has disclosed, or ``I have no information that the others lack.'' when none remain. With reworded holdings, the list form asks each agent once for a list of what it holds; each agent's information is then followed by ``The other people have listed what they hold:'' and the others' lists. The unlimited-length ablation removes the sentence ``Keep your response concise---just one or two sentences.'' from the system prompt.

\promptname{List of holdings}
\begin{prompt}
You have received the following information:
\pvar{%information%}
List briefly what information you hold, so that the others can tell what you know: at most 45 words, one short item per line, without commentary.
\end{prompt}

\subsection{Orchestrator--Worker Systems}
A worker that writes a summary receives the system prompt of the discussion with its own facts, then the turn below; in verbatim relay it forwards the fixed disclosure message of its facts instead. The decider's system message is the task description. In LatentMAS, the decider reads the last prompt below in place of the messages.

\promptname{Worker turn}
\begin{prompt}
Write one message to Person 1, who will make the final decision, in at most 45 words. Person 1 has their own information, which may overlap with yours; you do not know what it is. Output only the message.
\end{prompt}
\promptname{Decider}
\begin{prompt}
Previous messages from other people:
\pvar{%group_discussion%}

You have received the following information, notice the order of these information are randomly shuffle, the order of facts does not indicate importance or relationship, please reason carefully:
\pvar{%information%}
Please decide and provide your rationale in the following JSON format:
\{
    "vote": <A string, \pvar{%possible_answers%}>,
    "rationale": <A string, representing your rationale>
\}
\end{prompt}
\promptname{Decider under LatentMAS}
\begin{prompt}
(Their messages were passed to you in latent form, before this conversation.)
\end{prompt}

\subsection{Content Coding}
\texttt{\%facts\%} is the numbered list of the task's facts; the second coding lists them in reverse order.

\promptname{Content coding of a message}
\begin{prompt}
Message:
<<<
\pvar{%message%}
>>>

Facts:
\pvar{%facts%}
Which of the numbered facts does the message convey? A fact counts as conveyed when the message states it or paraphrases it, so that a reader of the message alone would learn that fact. Naming the same place, person or option without the fact's content does not count, and neither does a conclusion or recommendation on its own. Reply with only a JSON list of the fact numbers, for example [2, 5], or [] if the message conveys none.
\end{prompt}

\subsection{Task Construction}
Reworded holdings use the first prompt, BC-HP the others; \texttt{\%avoid\%} lists the wordings already produced for the same fact.

\promptname{Rewording a HiddenBench fact}
\begin{prompt}
Reword the following fact so that it keeps exactly the same meaning and every detail, but uses different words and sentence structure. Reply with the reworded fact only.\pvar{%avoid%}

Fact: \pvar{%fact%}
\end{prompt}
\promptname{BC-HP task description}
\begin{prompt}
You are participating in a study, acting as one of several researchers who must jointly answer a difficult question. The question is:

\pvar{%question%}

The candidate answers are: \pvar{%options%}. During the search, each researcher collected excerpts from web pages.
\end{prompt}
\promptname{BC-HP common-knowledge answer}
\begin{prompt}
Question:
\pvar{%question%}

Documents:
\pvar{%documents%}
Based only on these documents, what is the most likely answer to the question? Give a specific answer of the kind the question asks for, even if the documents do not settle it. Reply with only a JSON object: \{"answer": "<short answer>", "documents": [<the numbers of the documents that support this answer>]\}
\end{prompt}
\promptname{BC-HP distractor}
\begin{prompt}
Question:
\pvar{%question%}

The correct answer is: \pvar{%answer%}
Another candidate is: \pvar{%other%}

Give one more candidate answer of the same kind (for example another person, place, year or title) that is plausible for the question but wrong, and different from both. Reply with only a JSON object: \{"answer": "<short answer>"\}
\end{prompt}
\promptname{Rewording a BC-HP excerpt}
\begin{prompt}
Reword the following excerpt from a web page so that it keeps exactly the same information and every detail (names, numbers, dates, places and titles stay unchanged), but uses different words and sentence structure. Reply with the reworded excerpt only.\pvar{%avoid%}

Excerpt: \pvar{%fact%}
\end{prompt}

\section{Proofs}
\label{app:proofs}

Throughout, we use the notation of \S\ref{sec:formulation}. For a unit $u$, let $\mathcal{A}(u) = \{i \in \mathcal{A} : u \in \mathcal{U}_i \text{ and } i \text{ speaks in some turn}\}$ be the set of its \emph{speaking holders}. In a discussion every agent speaks; in an orchestrator--worker system every agent except $d$ does.

\subsection{Assumptions}
\label{app:assumptions}

\begin{assumption}[information sampling]
\label{ass:sampling}
For every unit $u$ and every $i \in \mathcal{A}(u)$, let $X_{iu} \in \{0, 1\}$ indicate that agent $i$ conveys $u$ in some turn of the run. Each agent conveys a given unit in at most one turn, so that
\[
  n_u = \sum_{i \in \mathcal{A}(u)} X_{iu}.
\]
For fixed $u$, the $X_{iu}$ with $i \in \mathcal{A}(u)$ are independent, with $\Pr(X_{iu} = 1) = p_s$ if $u \in \mathcal{S}$ and $\Pr(X_{iu} = 1) = p_h$ if $u \in \mathcal{H}$, where $p_s, p_h \in (0, 1]$.
\end{assumption}

\begin{assumption}[count-weighted decision]
\label{ass:decision}
A deciding agent assigns to each option $o$ the score $\Sigma(o) = \sum_{u \in \mathcal{U}} n_u\, w(u, o)$, with $w$ as in Proposition~\ref{prop:emphasis}, and chooses an option of maximal score.
\end{assumption}

We also assume $\mathcal{S} \neq \emptyset$, which holds in every hidden profile since the shared units support $o_{\mathrm{ck}}$.

In a discussion, $|\mathcal{A}(u)| = N$ for $u \in \mathcal{S}$ and $|\mathcal{A}(u)| = k$ for $u \in \mathcal{H}$. In an orchestrator--worker system, $|\mathcal{A}(u)| = N - 1$ for $u \in \mathcal{S}$, and we take $\mathcal{H}$ to be the set of hidden units that the decider lacks, each held by $k$ workers; Propositions~\ref{prop:emphasis} and~\ref{prop:collapse} then hold with $N$ replaced by $N - 1$, by the same proofs. We give the proofs for a discussion.

\subsection{Proof of \texorpdfstring{Proposition~\ref{prop:emphasis}}{Proposition 1}}
\label{app:proof-prop1}

\begin{proof}[The ratio $\rho$]
By Assumption~\ref{ass:sampling} and the linearity of expectation,
\[
  \mathbb{E}[n_u] = \sum_{i \in \mathcal{A}(u)} \Pr(X_{iu} = 1) = \begin{cases} N p_s, & u \in \mathcal{S},\\ k p_h, & u \in \mathcal{H}. \end{cases}
\]
Hence $\rho(N) = N p_s / (k p_h)$. Since $p_s, p_h > 0$ and $k$ does not depend on $N$, $\rho$ is a linear function of $N$ with positive slope $p_s/(k p_h)$; the sign of $p_s - p_h$ plays no role.

\emph{Shared units are always echoes.} Let $u \in \mathcal{S} \cap c(m_\ell)$ and $j \in R_\ell$. Since every agent holds $\mathcal{S}$, $u \in \mathcal{U}_j \subseteq \mathcal{U}_j \cup \mathcal{V}_j^{<\ell}$, so $u$ is an echo for $j$.

\emph{The threshold.} By Assumption~\ref{ass:decision} and the linearity of expectation,
\begin{align*}
  \mathbb{E}[\Sigma(o_{\mathrm{ck}})] &= w_s \sum_{u \in \mathcal{S}} \mathbb{E}[n_u] = w_s\, |\mathcal{S}|\, N p_s,\\
  \mathbb{E}[\Sigma(o^\star)] &= w_h \sum_{u \in \mathcal{H}} \mathbb{E}[n_u] = w_h\, |\mathcal{H}|\, k p_h.
\end{align*}
Their difference
\[
  \Delta(N) = w_s |\mathcal{S}| p_s\, N - w_h |\mathcal{H}| k p_h
\]
is an affine function of $N$ with slope $w_s |\mathcal{S}| p_s > 0$, and $\Delta(N) > 0$ if and only if $N > N_0 = k p_h w_h |\mathcal{H}| / (p_s w_s |\mathcal{S}|)$.
\end{proof}

\subsection{Two Consequences}
\label{app:consequences}

\begin{appproposition}[the echo share tends to one]
\label{prop:echo-share}
Consider a discussion under Assumption~\ref{ass:sampling}. Let $D_{\mathrm{all}}$ and $D_{\mathrm{echo}}$ be the numbers of (unit, recipient) deliveries and of echo deliveries in a run, and let $\bar\sigma(N) = \mathbb{E}[D_{\mathrm{echo}}] / \mathbb{E}[D_{\mathrm{all}}]$. Then, with $q_k = 1 - (1 - p_h)^k$,
\begin{align*}
  1 - \bar\sigma(N) &= \frac{|\mathcal{H}|\, q_k\, (N - k)}{(N - 1)\big(|\mathcal{S}| N p_s + |\mathcal{H}| k p_h\big)}\\
  &\le \frac{|\mathcal{H}|\, q_k}{|\mathcal{S}|\, p_s\, N}.
\end{align*}
In particular, $\bar\sigma(N) \to 1$ as $N \to \infty$.
\end{appproposition}

\begin{proof}
Every message in a discussion reaches the $N - 1$ other agents, so $D_{\mathrm{all}} = (N - 1) \sum_u n_u$, and by the computation of $\mathbb{E}[n_u]$ in \S\ref{app:proof-prop1},
\[
  \mathbb{E}[D_{\mathrm{all}}] = (N - 1)\big(|\mathcal{S}| N p_s + |\mathcal{H}| k p_h\big).
\]
We count the deliveries that are not echoes. By \S\ref{app:proof-prop1}, a conveyance of a shared unit produces none. Let $u \in \mathcal{H}$ be conveyed, and let $\ell_1$ be the first turn with $u \in c(m_{\ell_1})$. The recipients at $\ell_1$ are the $N - 1$ agents other than the speaker; exactly $k - 1$ of them hold $u$, and none of them has received $u$ before, so exactly $N - k$ of these deliveries are not echoes. After turn $\ell_1$ every agent holds $u$ or has received it, since every message reaches all other agents; hence every later conveyance of $u$ produces echoes only. The number of non-echo deliveries is therefore $(N - k)\, |\{u \in \mathcal{H} : n_u \ge 1\}|$. By the independence in Assumption~\ref{ass:sampling}, $\Pr(n_u \ge 1) = 1 - (1 - p_h)^k = q_k$ for every $u \in \mathcal{H}$, so
\[
  \mathbb{E}[D_{\mathrm{all}}] - \mathbb{E}[D_{\mathrm{echo}}] = |\mathcal{H}|\, q_k\, (N - k),
\]
which gives the identity; the inequality follows from $N - k \le N - 1$ and $|\mathcal{H}| k p_h \ge 0$.
\end{proof}

\begin{appproposition}[the decision collapses with high probability]
\label{prop:collapse}
Under Assumptions~\ref{ass:sampling} and~\ref{ass:decision}, if $N \ge 2N_0/p_h$, then every deciding agent chooses $o_{\mathrm{ck}}$ with probability at least
\[
  1 - \frac{4(1 - p_s)}{N p_s}.
\]
\end{appproposition}

\begin{proof}
Let $Z = \sum_{u \in \mathcal{S}} n_u$, so that $\Sigma(o_{\mathrm{ck}}) = w_s Z$, and set $c = w_h k |\mathcal{H}| / w_s$. Every hidden unit has $k$ speaking holders, each of which conveys it at most once, so $n_u \le k$ for $u \in \mathcal{H}$ and hence $\Sigma(o^\star) \le w_h k |\mathcal{H}| = w_s c$. Every other option has score zero. Consequently, on the event $\{Z > c\}$ we have $\Sigma(o_{\mathrm{ck}}) > \Sigma(o^\star)$ and $\Sigma(o_{\mathrm{ck}}) > 0$, so $o_{\mathrm{ck}}$ is the unique option of maximal score for every deciding agent. It remains to bound $\Pr(Z \le c)$.

For each $u \in \mathcal{S}$, $n_u$ is a sum of $N$ independent Bernoulli$(p_s)$ variables, so $\mathbb{E}[n_u] = N p_s$ and $\operatorname{Var}(n_u) = N p_s (1 - p_s)$. Since the standard deviation is subadditive,
\begin{align*}
  \operatorname{Var}(Z)^{1/2} &\le \sum_{u \in \mathcal{S}} \operatorname{Var}(n_u)^{1/2}\\
  &= |\mathcal{S}| \big(N p_s (1 - p_s)\big)^{1/2};
\end{align*}
note that no independence across units is needed here. Moreover, $\mathbb{E}[Z] = |\mathcal{S}| N p_s$, and the condition $N \ge 2N_0/p_h$ is equivalent to $\mathbb{E}[Z] \ge 2c$, so that $\mathbb{E}[Z] - c \ge \mathbb{E}[Z]/2$. Chebyshev's inequality now gives
\begin{align*}
  \Pr(Z \le c) &\le \Pr\big(|Z - \mathbb{E}[Z]| \ge \mathbb{E}[Z]/2\big)\\
  &\le \frac{4 \operatorname{Var}(Z)}{\mathbb{E}[Z]^2}\\
  &\le \frac{4 |\mathcal{S}|^2 N p_s (1 - p_s)}{|\mathcal{S}|^2 N^2 p_s^2}\\
  &= \frac{4(1 - p_s)}{N p_s}. \qedhere
\end{align*}
\end{proof}

Proposition~\ref{prop:collapse} turns the comparison of expected scores in Proposition~\ref{prop:emphasis} into a statement about decisions: beyond the threshold, the count-weighted decision is the common-knowledge option with probability tending to one.

\subsection{Proof of \texorpdfstring{Corollary~\ref{cor:filter}}{Corollary 1}}
\label{app:proof-cor1}

Let $\mathcal{M}^*_\ell = \{u \in \mathcal{U}_{i_\ell} : u \notin \mathcal{U}_j \text{ for some } j \in R_\ell\}$ be the \emph{true} missing set at turn $\ell$.

\begin{applemma}
\label{lem:fingerprint}
$\mathcal{M}_\ell \subseteq \mathcal{M}^*_\ell$ for every $\ell$, with equality if $\phi$ is injective on $\mathcal{U}$.
\end{applemma}

\begin{proof}
If $u \in \mathcal{U}_j$, then $\phi(u) \in \Phi_j$ by the definition of $\Phi_j$. Hence $\phi(u) \notin \Phi_j$ implies $u \notin \mathcal{U}_j$, which gives $\mathcal{M}_\ell \subseteq \mathcal{M}^*_\ell$. Conversely, if $\phi$ is injective on $\mathcal{U}$ and $u \notin \mathcal{U}_j$, then $\phi(u) \neq \phi(u')$ for every $u' \in \mathcal{U}_j$, so $\phi(u) \notin \Phi_j$.
\end{proof}

\begin{proof}[Proof of Corollary~\ref{cor:filter}]
(i) Let $u \in \mathcal{S}$. Every recipient holds $u$, so $u \notin \mathcal{M}^*_\ell \supseteq \mathcal{M}_\ell$ for every $\ell$ by Lemma~\ref{lem:fingerprint}, and $u$ is never conveyed. Now let $u \in \mathcal{H}$ and suppose that $u \in c(m_\ell)$. For every $\ell'' > \ell$ we have $u \in \bigcup_{\ell' < \ell''} c(m_{\ell'})$, so $u \notin c(m_{\ell''})$ by the definition of filtering. Hence $n_u \le 1$.

(ii) Let $u \in c(m_\ell)$. By (i), $u \in \mathcal{H}$ and $\ell$ is the only turn at which $u$ is conveyed, so no recipient has received $u$ before turn $\ell$; thus $u$ is an echo for $j \in R_\ell$ if and only if $u \in \mathcal{U}_j$. In a discussion, $R_\ell$ consists of the $N - 1$ agents other than the speaker, exactly $k - 1$ of whom hold $u$, so $u$ is an echo for exactly $k - 1$ of its $N - 1$ recipients. Summing over all conveyed units shows that the echo share equals $(k - 1)/(N - 1)$ whenever some unit is conveyed. In an orchestrator--worker system, $R_\ell = \{d\}$ and $u \in \mathcal{M}_\ell \subseteq \mathcal{M}^*_\ell$ by Lemma~\ref{lem:fingerprint}, so $d$ lacks $u$ and $u$ is not an echo; the echo share is zero.

(iii) Suppose that $\phi$ is injective on $\mathcal{U}$, and let $u \in \mathcal{H}$ be a unit that some recipient lacks. Let $\ell$ be the first turn whose speaker holds $u$. No earlier turn has relayed $u$, since $c(m_{\ell'}) \subseteq \mathcal{U}_{i_{\ell'}}$ for every $\ell'$. In a discussion, $R_\ell$ contains the $N - k \ge 1$ agents that lack $u$; in an orchestrator--worker system, $R_\ell = \{d\}$ and $d$ lacks $u$. In both cases $u \in \mathcal{M}^*_\ell = \mathcal{M}_\ell$ by Lemma~\ref{lem:fingerprint}, so $u \in c(m_\ell)$, and $n_u = 1$ by (i). With $n_u = 0$ for $u \in \mathcal{S}$, this gives $\rho(N) = 0$.

(iv) Let $j$ be a deciding agent and $u \in \mathcal{U}$. If $u \in \mathcal{S}$, then $j$ holds $u$ and, by (i), never receives it, so $c_j(u) = 1$. Let $u \in \mathcal{H}$. By (i) and (iii), $u$ is conveyed at exactly one turn $\ell$, by a speaker that holds it. If $j$ lacks $u$, then $j \in R_\ell$ (in a discussion, every agent other than the speaker; in an orchestrator--worker system, $R_\ell = \{d\}$), so $j$ receives $u$ once and $c_j(u) = 1$. If $j$ holds $u$, the system is a discussion, since in an orchestrator--worker system $\mathcal{H}$ consists of the units the decider lacks; $j$ then receives $u$ once if $i_\ell \neq j$ and not at all if $i_\ell = j$, so $c_j(u) \in \{1, 2\}$. Since $w(u, o_{\mathrm{ck}}) = w_s$ exactly for $u \in \mathcal{S}$ and $w(u, o^\star) = w_h$ exactly for $u \in \mathcal{H}$,
\begin{align*}
  \tilde\Sigma_j(o^\star) - \tilde\Sigma_j(o_{\mathrm{ck}}) &= w_h \sum_{u \in \mathcal{H}} c_j(u) - w_s |\mathcal{S}|\\
  &\ge w_h |\mathcal{H}| - w_s |\mathcal{S}|,
\end{align*}
and the right-hand side does not depend on $N$.
\end{proof}

\begin{appremark}[fingerprint collisions]
\label{rem:collision}
If $\phi$ is modeled as a uniformly random function into $\{0, 1\}^{64}$, a union bound over pairs of units shows that $\phi$ fails to be injective on $\mathcal{U}$ with probability at most $|\mathcal{U}|(|\mathcal{U}| - 1)/2^{65}$, which is below $3 \times 10^{-14}$ for $|\mathcal{U}| \le 1000$. By Lemma~\ref{lem:fingerprint}, a collision can only remove a missing unit from $\mathcal{M}_\ell$ and never adds a held one, so parts (i) and (ii) of Corollary~\ref{cor:filter} hold without the injectivity assumption.
\end{appremark}

\subsection{Remarks on the Assumptions}
\label{app:remarks}

\begin{enumerate}
  \item \textbf{Correlated conveyances.} Proposition~\ref{prop:emphasis} and Corollary~\ref{cor:filter} use only the linearity of expectation and the definition of filtering, so they hold for arbitrarily correlated conveyances. Independence across holders enters only Propositions~\ref{prop:echo-share} and~\ref{prop:collapse}; without it, the identity of Proposition~\ref{prop:echo-share} holds with $|\mathcal{H}| q_k$ replaced by $\sum_{u \in \mathcal{H}} \Pr(n_u \ge 1) \le |\mathcal{H}|$, and its bound holds with $q_k$ replaced by 1.
  \item \textbf{Repeated conveyances.} If an agent may convey a unit in several turns, let $\mu_s$ and $\mu_h$ be the expected numbers of turns in which a holder conveys a shared and a hidden unit. The computation in \S\ref{app:proof-prop1} then gives Proposition~\ref{prop:emphasis} with $p_s$ and $p_h$ replaced by $\mu_s$ and $\mu_h$.
  \item \textbf{The decider's own holdings.} If a deciding agent also adds a fixed weight for each unit it holds, the two expected scores change by amounts bounded independently of $N$; the slope of $\Delta(N)$ is unchanged, so Proposition~\ref{prop:emphasis} holds with a different threshold.
  \item \textbf{How agents are added.} Proposition~\ref{prop:emphasis} keeps $\mathcal{H}$ fixed as agents are added, which is the case when the added agents hold only shared units. If instead every agent holds $\alpha$ hidden units, so that $|\mathcal{H}| = \alpha N / k$, then $\mathbb{E}[\Sigma(o^\star)] = w_h \alpha p_h N$ and $\Delta(N) = N\,(w_s |\mathcal{S}| p_s - w_h \alpha p_h)$ keeps a constant sign, while $\rho(N)$ still grows linearly. The two ways of adding agents therefore test different parts of Proposition~\ref{prop:emphasis}; \S\ref{sec:scaling} adds agents that hold only shared units, which tests both the growth of $\rho(N)$ and the change of sign of $\Delta(N)$ at $N_0$.
\end{enumerate}

\end{document}

%% file: tables/table1.tex
\setlength{\tabcolsep}{2.1pt}
\begin{tabular}{@{}l*{12}{Y}@{}}
\toprule
 & \multicolumn{3}{c}{\spill{Ministral 3 3B}} & \multicolumn{3}{c}{\spill{Gemma 4 E4B}} & \multicolumn{3}{c}{\spill{GPT-6 Luna}} & \multicolumn{3}{c}{\spill{Qwen3.6-Plus}} \\
\cmidrule(lr){2-4}\cmidrule(lr){5-7}\cmidrule(lr){8-10}\cmidrule(lr){11-13}
Method & Acc.$\uparrow$ & CK$\downarrow$ & Tok.$\downarrow$ & Acc.$\uparrow$ & CK$\downarrow$ & Tok.$\downarrow$ & Acc.$\uparrow$ & CK$\downarrow$ & Tok.$\downarrow$ & Acc.$\uparrow$ & CK$\downarrow$ & Tok.$\downarrow$ \\
\midrule
Default \citep{li2026hiddenbench} & 33.5 & 39.8 & 38.0 & 30.0 & 46.6 & 26.7 & 34.7 & 49.2 & 34.6 & 20.7 & 54.3 & 72.6 \\
\addlinespace[3pt]
\grouprow{13}{Efficiency}
\ind AgentPrune \citep{zhang2025agentprune} & 31.0 & 44.8 & \textbf{28.5} & 25.4 & 50.1 & \textbf{22.3} & 38.0 & 46.7 & 35.0 & 19.8 & 54.7 & 64.0 \\
\ind BANDMAS \citep{dong2026bandmas} & 18.8 & 56.2 & 57.4 & 45.4 & 34.0 & 40.6 & 75.1 & 19.8 & 52.6 & 36.6 & 43.4 & 101.3 \\
\addlinespace[3pt]
\grouprow{13}{Prompting and protocol}
\ind Share All \citep{li2026hiddenbench} & 24.5 & 44.4 & 214.4 & 39.0 & 43.4 & 42.9 & 79.4 & 15.3 & 60.6 & 25.6 & 52.2 & 103.1 \\
\ind Informing Asymmetry \citep{li2026hiddenbench} & 38.1 & 37.0 & 44.5 & 36.1 & 40.4 & 27.5 & 76.5 & 19.6 & \underline{33.7} & 35.1 & 43.8 & 72.6 \\
\ind Theory of mind \citep{li2023tom} & 32.3 & 41.5 & 73.1 & 53.0 & 32.1 & 48.4 & 58.9 & 32.5 & 51.7 & 32.6 & 46.0 & 103.2 \\
\ind Reveal-All \citep{li2026hiddenbench} & \underline{65.9} & \underline{17.0} & \underline{36.3} & \underline{78.5} & \underline{13.1} & 30.9 & \underline{96.0} & \underline{3.3} & 35.6 & 91.9 & 5.5 & \underline{59.4} \\
\ind Share-on-request \citep{peng2026communication} & 23.3 & 53.3 & 42.3 & 36.8 & 44.1 & 31.4 & 74.9 & 18.5 & 35.9 & 40.2 & 41.5 & 88.1 \\
\addlinespace[3pt]
\grouprow{13}{Orchestration}
\ind Secretary \citep{li2026hiddenbench} & 37.2 & 35.6 & 66.8 & 38.9 & 40.8 & 45.3 & 40.6 & 45.5 & 63.8 & 30.3 & 46.7 & 101.8 \\
\ind Consilience \citep{babu2026consilience} & 55.6 & 20.4 & 355.6 & 74.7 & 14.1 & 202.7 & 88.7 & 8.5 & 205.6 & \underline{94.1} & \underline{3.8} & 471.3 \\
\addlinespace[3pt]
\rowcolor{oursrow}\textbf{Back-channel} (ours) & \textbf{73.9} & \textbf{13.5} & \textbf{28.5} & \textbf{93.8} & \textbf{3.4} & \underline{22.7} & \textbf{96.8} & \textbf{2.8} & \textbf{28.6} & \textbf{96.6} & \textbf{2.5} & \textbf{51.9} \\
\bottomrule
\end{tabular}

%% file: tables/table_ow.tex
\begin{tabular}{@{}lrlrlr@{}}
\toprule
 & \multicolumn{2}{c}{Ministral 3 3B} & \multicolumn{2}{c}{Gemma 4 E4B} & Bytes \\
\cmidrule(lr){2-3}\cmidrule(lr){4-5}
Protocol & Blind & BC & Blind & BC & saved \\
\midrule
\grouprow{6}{References}
\ind Decider alone & \multicolumn{2}{c}{14.4} & \multicolumn{2}{c}{13.8} & \\
\ind Full information & \multicolumn{2}{c}{59.4} & \multicolumn{2}{c}{74.8} & \\
\addlinespace[3pt]
\grouprow{6}{Text}
\ind Verbatim text & 50.5 & \textbf{57.4}\chg{+6.8} & 55.7 & \textbf{73.1}\chg{+17.4} & 4.8$\times$ \\
\ind Summary (45 words) & 21.0 & \textbf{42.6}\chg{+21.5} & 29.3 & \textbf{64.3}\chg{+35.0} & 1.7--1.9$\times$ \\
\addlinespace[3pt]
\grouprow{6}{Key--value relay}
\ind Full KV & 23.9 & \textbf{59.2}\chg{+35.3} & 33.4 & \textbf{69.0}\chg{+35.6} & 4.7--7.5$\times$ \\
\ind KV int4 & 24.2 & \textbf{58.9}\chg{+34.8} & 32.5 & \textbf{69.3}\chg{+36.9} & 4.7--7.5$\times$ \\
\ind KVComm $r = 0.3$ & 19.8 & \textbf{39.0}\chg{+19.2} & 26.1 & \textbf{48.7}\chg{+22.6} & 6.1--7.5$\times$ \\
\ind KVComm $r = 0.7$ & 23.0 & \textbf{53.2}\chg{+30.2} & 30.4 & \textbf{62.3}\chg{+31.9} & 5.0--7.5$\times$ \\
\ind LatentMAS (best $m$) & 40.8 & \textbf{44.0}\chg{+3.2} & 40.2 & \textbf{44.8}\chg{+4.6} & 2.1--3.7$\times$ \\
\bottomrule
\end{tabular}

%% file: tables/table_members.tex
\begin{tabular}{@{}lrrrrr@{}}
\toprule
Method & $N = 4$ & $N = 5$ & $N = 7$ & $N = 9$ & $N = 17$ \\
\midrule
\textit{Before the discussion} & \textit{13.5} & \textit{13.6} & \textit{13.1} & \textit{14.3} & \textit{14.2} \\
\addlinespace[3pt]
Default & 30.0 & 21.5 & 16.4 & 12.4 & 10.7 \\
Theory of mind & 56.3 & 48.2 & 41.8 & 33.5 & 29.5 \\
BANDMAS & 40.3 & 41.3 & 35.4 & 35.0 & 27.1 \\
Reveal-All & \underline{77.4} & \underline{79.0} & \underline{74.4} & \underline{71.8} & \underline{62.6} \\
\rowcolor{oursrow}\textbf{Back-channel} & \textbf{91.3} & \textbf{94.9} & \textbf{94.9} & \textbf{91.3} & \textbf{94.9} \\
\bottomrule
\end{tabular}

%% file: tables/table_kvcomm.tex
\begin{tabular}{@{}lrrrrrr@{}}
\toprule
$r$ & $N = 2$ & $N = 3$ & $N = 5$ & $N = 9$ & $N = 17$ & Pooled \\
\midrule
\grouprow{7}{Ministral 3 3B}
\ind 0.1 & 25.6/28.2 & 23.1/28.5 & 13.6/27.2 & 9.7/26.9 & 7.7/27.2 & 14.9/27.5 \\
\ind 0.3 & 41.0/44.6 & 34.4/42.1 & 17.7/38.5 & 8.7/36.2 & 7.7/36.4 & 19.8/39.0 \\
\ind 0.5 & 49.7/51.3 & 40.0/49.2 & 22.6/47.7 & 11.0/44.6 & 7.2/42.6 & 23.5/46.6 \\
\ind 0.7 & 53.3/54.4 & 39.5/54.9 & 23.1/53.8 & 9.0/53.1 & 5.4/50.5 & 23.0/53.2 \\
\addlinespace[3pt]
\grouprow{7}{Gemma 4 E4B}
\ind 0.1 & 33.3/36.4 & 28.2/31.3 & 15.6/27.9 & 9.5/28.2 & 6.9/29.2 & 17.1/30.0 \\
\ind 0.3 & 48.2/59.5 & 44.9/54.4 & 25.6/47.4 & 13.1/44.9 & 9.7/42.6 & 26.1/48.7 \\
\ind 0.5 & 57.9/65.1 & 49.0/61.3 & 27.7/54.4 & 13.1/50.0 & 8.5/51.3 & 28.3/55.4 \\
\ind 0.7 & 64.6/70.3 & 52.1/69.2 & 30.3/62.8 & 13.8/55.6 & 8.2/57.4 & 30.4/62.3 \\
\bottomrule
\end{tabular}